%% file: main.tex
\documentclass{article}
\usepackage{microtype}
\usepackage{graphicx}
\usepackage{booktabs}
\usepackage{tabularx}
\usepackage{placeins}
\usepackage{stfloats}
\usepackage{flushend}
\usepackage{amsmath,amssymb,mathtools}
\usepackage{url}
\usepackage{hyperref}
\usepackage[preprint]{icml2027}
\usepackage{etoolbox}
\hypersetup{pdfsubject={Preprint},pdfauthor={}}
\usepackage{listings}

\icmltitlerunning{Paper2ALE: Synthesizing Verifiable Long-Horizon Agents' Last Exam--Style Tasks from Research Papers}
\newcommand{\pale}{\textsc{Paper2ALE}}

\newcommand{\verifier}{\mathcal{V}}

\newcounter{paperauthor}
\newcommand{\PaperEmail}[1]{%
  \begingroup
  \footnotesize
  \urlstyle{tt}%
  \def\UrlBigBreaks{\do\@}%
  \def\UrlBreaks{\do\.\do\_\do\-}%
  \href{mailto:\detokenize{#1}}{\nolinkurl{#1}}\par
  \endgroup}
\newcommand{\PaperAuthor}[4]{%
  \stepcounter{paperauthor}%
  \ifblank{#1}{}{\addtofullauthorlist{#1}}%
  \begin{minipage}[t]{0.32\textwidth}
    \centering
    \textbf{\ifblank{#1}{[Author \arabic{paperauthor}]}{#1}}\par
    \small\ifblank{#2}{[Affiliation \arabic{paperauthor}]}{#2}\par
    \ifblank{#3}{{\footnotesize\ttfamily[Email \arabic{paperauthor}]}}{\PaperEmail{#3}}\par
    \ifblank{#4}{}{{\footnotesize\itshape #4\par}}%
  \end{minipage}%
  \ifnum\value{paperauthor}=3\par\vspace{9pt}\noindent
  \else\ifnum\value{paperauthor}=6\par
  \else\hfill\fi\fi\ignorespaces}

\makeatletter
\renewcommand{\printAffiliationsAndNotice}[1]{%
  \global\icml@noticeprintedtrue
  \fancypagestyle{paperfirst}{%
    \fancyhf{}\fancyfoot[L]{\footnotesize\Notice@String}%
    \fancyfoot[C]{\thepage}\renewcommand{\headrulewidth}{0pt}}%
  \thispagestyle{paperfirst}}
\makeatother

\begin{document}
\twocolumn[
\icmltitle{Paper2ALE: Synthesizing Verifiable Long-Horizon Agents' Last Exam--Style Tasks from Research Papers}
\noindent\input{authors.tex}\icmlkeywords{Agent Evaluation, Task Synthesis, AI for Science, Long-Horizon Tasks}
\vskip 0.20in
]
\printAffiliationsAndNotice{}

\begin{abstract}
Agents' Last Exam (ALE) evaluates AI agents on realistic, expert-level workflows with verifiable outcomes, but its reliance on experts for task construction limits scalability. We propose \pale{}, an AI agent system that automatically generates verifiable, long-horizon scientific tasks from research papers, code, and data. \pale{} adopts a multi-step, multi-shot approach to reproduce experiments, using execution logs to diagnose failures and verified intermediate results to repair and retry failed steps. It then constructs task-specific verifiers that assess numerical accuracy and protocol compliance based on reproduction evidence. Across 24 workflows from nine papers in numerical methods and optimization, 18 \pale{} tasks pass expert review directly (compared with 13 for independent best-of-three synthesis), with four additional tasks passing after minor edits. With one rollout per task, the best of five frontier agent systems passes only 10 of the 22 tasks, revealing three key scientific failure modes, namely protocol violations, upstream error propagation, and inconsistencies between reasoning and execution. Our code, benchmark tasks, and evaluation infrastructure are available at
\url{https://github.com/ruihuabunny/ALE-factory}.
\end{abstract}

\section{Introduction}
\label{sec:intro}

AI agents are becoming increasingly proficient in planning multi-step actions, using individual tools, and iterating on feedback. A central question is whether these capabilities can translate into reliable performance across complex, long-horizon workflows. Agents' Last Exam (ALE) addresses this question by evaluating agents' ability to complete professional workflows and deliver verifiable results~\citep{p2alecomp_sun2026}. ALE comprises tasks derived from expert-completed projects across diverse professional domains. Unlike conventional benchmarks that assess individual agent capabilities in isolation, ALE requires agents to integrate multiple capabilities within a single workflow and assesses their deliverables against expert-defined criteria~\citep[Sec.~1]{p2alecomp_sun2026}. This design makes ALE particularly relevant to real-world applications. However, extending ALE to diverse scientific workflows faces a scalability bottleneck, i.e., constructing each task requires substantial domain expertise to specify experimental protocols, establish reference results, and design reliable verification criteria.

Research papers, together with their accompanying code and datasets, provide a natural foundation for addressing this challenge. Papers specify scientific objectives and report experimental results, while code and datasets provide the computational procedures and inputs necessary for reproduction~\citep{sandve2013reproducible}. Together, these materials constitute a rich source of expert-designed scientific workflows with established objectives and reference outcomes. Automatically converting them into executable and verifiable tasks could substantially reduce manual task construction efforts, enabling scientific agent benchmarks to scale with the growing body of published research.

Automated task construction, however, presents three interrelated challenges. First, experimental protocol reconstruction requires reconciling information across papers, code repositories, and datasets, as essential implementation details are often incompletely specified or distributed across these sources. Second, long-horizon experimental reproduction involves multiple interdependent computational steps, where intermediate errors can propagate throughout the workflow, necessitating intermediate validation, failure diagnosis, and recovery. Third, scientifically valid verifier construction requires more than establishing reference results, as numerical agreement does not necessarily imply adherence to the prescribed experimental protocol. Reliable verification therefore requires explicit correspondence among scientific claims, experimental protocols, execution artifacts, and grading criteria. These challenges motivate an evidence-driven approach to benchmark construction, in which experimental reproduction establishes both reference outcomes and the computational evidence needed for verification.\looseness=-1

In this paper, we propose \mbox{\pale{}}, an agentic system that automatically constructs verifiable long-horizon scientific tasks from research papers and their accompanying code and datasets by reproducing published experiments. The central idea is to ground task and verifier construction in computational evidence obtained through experimental reproduction. To this end, \mbox{\pale{}} employs a multi-step, multi-shot synthesis procedure that decomposes each experiment into interdependent stages. Upon failure, \mbox{\pale{}} analyzes execution logs to diagnose the cause and reuses verified intermediate results to repair and retry the failed stage without restarting the workflow. The accumulated execution evidence informs the construction of task instructions, reference results, and protocol-aware verifiers. Each synthesized task undergoes expert auditing before inclusion in the benchmark. The main contributions are summarized as follows.

\noindent\textbf{1. Automated construction of scientifically verifiable tasks.}
  \mbox{\pale{}} converts published experiments into expert-level benchmark tasks, each comprising public instructions, a resettable execution environment, and a private verifier. For every scientific claim, it identifies the corresponding experimental protocol, execution artifacts, and grading criteria. This \emph{claim--protocol--artifact--criterion alignment} enables verification that goes beyond numerical agreement, assessing whether the reported results are supported by evidence obtained under the prescribed protocol.

\noindent\textbf{2. Multi-step, multi-shot synthesis.}
  \mbox{\pale{}} synthesizes tasks by iteratively retrying individual stages, using accumulated execution evidence and verified intermediate results to recover from failures. Across 24 workflows from nine papers in numerical methods and optimization, it generates 18 tasks that pass expert review directly, compared with 13 for independent best-of-three synthesis, 11 for single-rollout synthesis, and none for staged synthesis with a single attempt per stage (Table~\ref{tab:ablation}). These results demonstrate the benefit of combining workflow decomposition with evidence-informed failure recovery. Four additional tasks pass after minor revisions, yielding a benchmark of 22 \pale{} tasks.

\noindent\textbf{3. Single-rollout evaluation and task difficulty.}
\mbox{\pale{}} separates multi-stage, multi-shot synthesis from single-rollout evaluation. Each candidate agent receives a fresh environment without access to synthesis traces or reference outputs. Among five evaluated agent systems,
\texttt{GPT-\allowbreak{}6.1-\allowbreak{}Sol-\allowbreak{}Max} with Codex achieves the highest pass rate, completing 10 of the 22 tasks, while no other system completes more than four (Figure~\ref{tab:frontier-evaluation}). These results suggest that \mbox{\pale{}} tasks can be as challenging as those in ALE.

\noindent\textbf{4. Implications for scientific agent evaluation.}
We provide empirical evidence that outcome verifiers relying solely on numerical agreement can overstate the scientific correctness of agent submissions. Our failure analysis reveals that agents can reproduce reported values despite violating experimental protocols, propagating upstream errors, or
disregarding identified accuracy problems (Section~\ref{sec:candidate-failures}). These findings motivate the development of protocol-aware outcome verifiers for scientific agent evaluation.

\section{Related Work}
\label{sec:related}

\begin{table}[!ht]
\caption{Task construction and evaluation capabilities. Numerical science excludes standard ML training and software repair. Outcome verification covers workflow results and excludes tests of individual tools.}
\label{tab:related-comparison}
\centering
\small
\setlength{\tabcolsep}{2pt}
\begin{tabular*}{\columnwidth}{@{\extracolsep{\fill}}lcccc@{}}
\toprule
Work & \shortstack{Numerical\\science} & \shortstack{Auto.\\env.} & \shortstack{Auto.\\tasks} & \shortstack{Outcome\\verifier} \\
\midrule
Paper2Agent & $\checkmark$ & $\checkmark$ & $\times$ & $\times$ \\
PaperCoder & $\times$ & $\times$ & $\times$ & $\checkmark$ \\
ResearchGym & $\times$ & $\times$ & $\times$ & $\checkmark$ \\
PaperBench & $\times$ & $\times$ & $\times$ & $\checkmark$ \\
PaperBenchX & $\checkmark$ & $\times$ & $\times$ & $\checkmark$ \\
SWE-smith & $\times$ & $\checkmark$ & $\checkmark$ & $\checkmark$ \\
R2E-Gym & $\times$ & $\checkmark$ & $\checkmark$ & $\checkmark$ \\
ALE & $\checkmark$ & $\times$ & $\times$ & $\checkmark$ \\
\midrule
\textbf{\pale{} (Ours)} & $\checkmark$ & $\checkmark$ & $\checkmark$ & $\checkmark$ \\
\bottomrule
\end{tabular*}
\end{table}

\paragraph{Task construction and outcome verification.}
Conventional benchmarks rely on domain experts to author tasks. In ALE, experts supplied professional projects together with reference deliverables and rubrics~\citep{p2alecomp_sun2026}. ScienceAgentBench~\citep{chen2025scienceagentbench}, SciWorkBench~\citep{zhang2026sciworkbench}, and SCI-AGENT-EXAM~\citep{zhong2026sciagentexam} graded scientific workflows through executable checks, rubrics, or both. SWE-bench Science~\citep{xu2026swebenchscience} targeted engineering tasks drawn from scientific software repositories, and DiscoveryBench~\citep{majumder2025discoverybench} combined manually extracted workflows with automatically generated synthetic tasks for hypothesis discovery. In all of these, task authorship rests with humans. \mbox{\pale{}} inverts this division of labor: Given a target experiment in numerical methods or optimization, it automatically generates the task instructions, a resettable environment, and a private outcome verifier, while experts only validate the task and its grading criteria against the original experiment (Table~\ref{tab:related-comparison}).\looseness=-1

\paragraph{Scientific reproduction.}
Reproduction-oriented benchmarks make replication itself the evaluated task. CORE-Bench~\citep{siegel2024corebench} supplied the authors' code and data; PaperBench~\citep{starace2025paperbench} required agents to replicate machine learning papers from scratch, graded by rubrics from the original authors; PaperBenchX~\citep{p2alecomp_unipat2026} replayed submissions in clean environments to verify the evidence behind each claim; and ResearchGym~\citep{p2alecomp_garikaparthi2026} asked agents to improve on published baselines. \mbox{\pale{}} instead treats reproduction as an internal instrument of task synthesis, in which execution logs determine which artifacts candidates must submit, and reproduced outputs supply the private reference values for grading.

\paragraph{Tools and execution environments.}
Paper2Agent~\citep{p2alecomp_miao2026} converted research code into interactive tools, and PaperCoder~\citep{seo2026paper2code} generated implementations from machine learning papers. SWE-Gym~\citep{pan2025swegym}, SWE-smith~\citep{yang2025swesmith}, and R2E-Gym~\citep{p2alecomp_jain2025} paired repository-derived tasks with executable environments and tests. S1-NexusAgent~\citep{s1nexusagent2026} separated planning from execution and distilled reusable skills from execution traces. \mbox{\pale{}} adopts the same planning--execution separation to a different end, where retained execution records diagnose failed steps, resume synthesis from verified intermediate results, and supply the ground truth for the verifier.

\paragraph{Preservation of experimental protocols.}
RSI-Forge turns papers into executable environments and reimplements each method as a baseline for subsequent improvement. \citet[Sec.~4.4]{wang2026rsiforge} report that simplifying experiments to fit compute budgets can silently erode fidelity to the source paper. For example, RSI-Forge reports a visual decoding task that investigates whether audio or text representations better support the classification of unseen visual categories from electroencephalography (EEG) signals. The synthesized task retained the 50-way zero-shot classification objective and the comparison between audio and text representations. However, expert review found that synthetic low-dimensional arrays replaced real THINGS-EEG recordings and pretrained feature extraction pipelines, while a linear Gaussian brain model replaced the original trimodal BraVL variational autoencoder~\citep[App.~B.2.1]{wang2026rsiforge}. These substitutions preserved the research question but changed the experimental conditions under which the original claim was established. \mbox{\pale{}} counters such drift by construction. Multi-stage, multi-shot reproduction preserves the original experimental protocol and its evidence, and the \emph{claim--protocol--artifact--criterion alignment} binds each grading criterion to the artifact it grades, the protocol step that produces that artifact, and the scientific claim it must support.

\section{Problem Overview}
\label{sec:problem}

Given a research paper, its code repository, and the associated data, our goal is to convert a specified scientific experiment into an executable task with a private outcome verifier. A task should preserve the scientific claim and experimental protocol while specifying the artifacts required to verify successful reproduction.

\mbox{\pale{}} first validates the source materials, reconstructs the experimental workflow, and reproduces the target experiment through multiple stages and attempts. Each attempt can reuse execution evidence from earlier attempts to diagnose failures and repair incomplete steps. The compiler then uses the accumulated evidence to construct the task and its verifier, linking each grading criterion to the corresponding artifact, protocol step, and scientific claim.

After independent expert review, a candidate agent receives the public task materials and completes the workflow in a single rollout in a fresh environment. The synthesis trajectory, reference artifacts, and verifier remain private. The verifier checks both numerical accuracy and protocol compliance, awards partial credit, and requires a perfect score for a full pass.

\section{Evidence-Grounded Multi-Stage Synthesis}
\label{sec:method}

We propose \pale{}, a multi-stage, multi-shot synthesis method that grounds scientific task construction in experimental reproduction. Given a research paper and its accompanying code and data, our approach reconstructs the experimental workflow and reproduces the target experiment. We then use the resulting execution evidence to jointly construct an executable task and a private outcome verifier that checks both numerical accuracy and protocol compliance.

\begin{figure*}[t]
\centering
\includegraphics[trim=0 28bp 0 46bp,clip,scale=0.36]{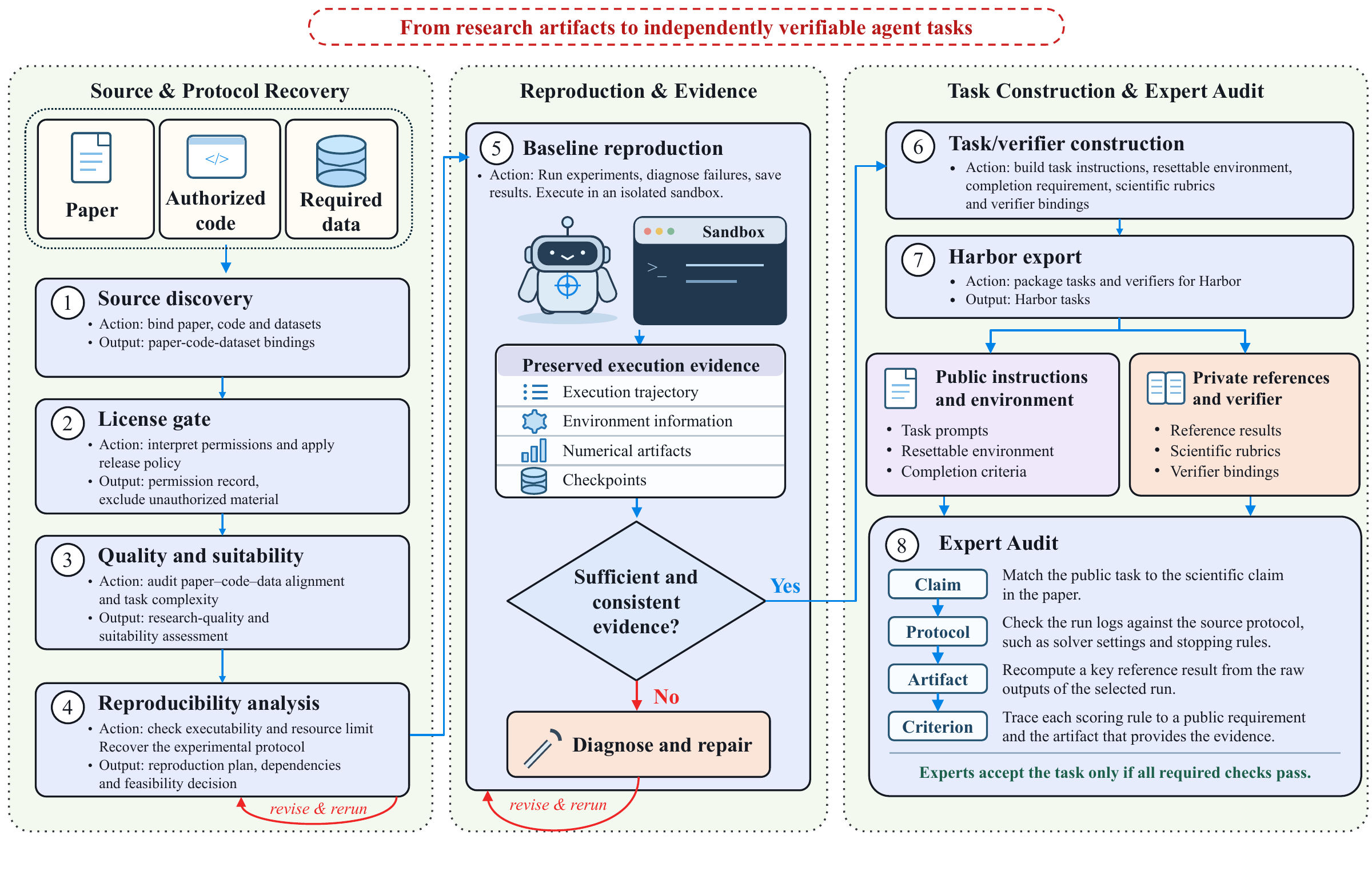}%
\caption{From research artifacts to independently verifiable agent tasks. The \pale{} pipeline preserves scientific evidence across stages, from source preparation through independent expert audit.}
\label{fig:pipeline}
\end{figure*}

\subsection{From Source Materials to an Audited Task}
\label{sec:source}

Figure~\ref{fig:pipeline} illustrates the overall architecture of \mbox{\pale{}}, which comprises eight stages. In Stages~1--3, \mbox{\pale{}} assesses the suitability of the source materials for reproducing the target experiment. In Stages~4--5, it reconstructs the experimental protocol and reproduces the experiment accordingly. In Stages~6--7, it uses the resulting execution evidence to construct and package the task and its private outcome verifier. In Stage~8, independent domain experts audit each task package to verify \emph{claim--protocol--artifact--criterion alignment} before its inclusion in the benchmark.

\paragraph{Source preparation and validation (Stages~1--3).}
In Stage~1, \mbox{\pale{}} identifies the research paper, code repository, and datasets or problem instances associated with the target experiment. In Stage~2, it checks whether the applicable licenses are mutually compatible and permit redistribution of the required materials. In Stage~3, it verifies that the paper reports the target experiment, that the repository implements the method described in the paper, and that the implementation supports the specified input data and schema.\looseness=-1

\paragraph{Reproduction planning (Stage~4).}
\pale{} inspects the source code and decomposes the workflow into a sequence of milestones. For each milestone, it identifies the required inputs, scientific operation, dependencies, and completion criteria. The reproduction protocol specifies the problem instances, solver or method versions, parameter settings, measurement units, aggregation rules, numerical tolerances, and controls for randomness. The compiler traces each protocol choice to a source passage, code file, or execution record and flags unsupported assumptions. Together, these steps establish the \emph{claim--protocol--artifact--criterion alignment} that defines successful reproduction. For example, reproducing a solver runtime comparison requires identifying the exact problem instances, solver settings, and timing protocol, as well as specifying which measurements to collect, how to aggregate them, and how to verify the reported results.

\paragraph{Execution and repair (Stage~5).}
A coding agent executes the plan in an isolated sandbox and checks each milestone against its completion criteria. The agent can modify only its assigned workspace. The host records the commands, code changes, generated files, numerical outputs, and standard output and error streams, as well as the workspace checkpoints. When a step fails, the next attempt examines the diagnostics and revises the reproduction plan. It can resume from a checkpoint and reuse intermediate artifacts that remain valid. For example, if the measurements satisfy the protocol but the aggregation is incorrect, the agent can recompute the summary statistics directly from the recorded measurements. The compiler retains the evidence from earlier attempts so that later stages can determine which run supports each reference value.

\paragraph{Task and verifier construction (Stages~6--7).}
In Stage~6, LLM agents write the instructions and completion criteria and build a resettable environment. The environment fixes the source revisions and dependencies and configures access to the data and any required solver licenses. The compiler also derives a private rubric from the workflow and the reference run. Each criterion must correspond to a requirement that the candidate can infer from the public instructions. For each scored instance, the rubric identifies the problem and dataset, the submitted file or field to inspect, the metric and reference calculation, the numerical tolerance, and the supporting evidence.
Where available, the verifier uses the checks specified in the source materials, including residuals, feasibility conditions, objective gaps, and stopping rules. If the source provides no applicable check, the verifier uses a predefined tolerance on the sup norm of the difference for the same problem instance. In Stage~7, the public and private components are exported separately in Harbor format~\citep{p2aleharbor2026}.

\paragraph{Expert audit (Stage~8).}
Expert researchers in numerical methods and optimization formed two groups to cross-audit the frozen packages. They checked the public requirements against the source experiment, traced private reference values to the selected execution records, and independently recomputed at least one key quantity per audited reference run. They also checked that the tasks were executable, that the rubrics covered the stated requirements, and that the public materials did not disclose private answers. The audit classifies each original package before any edits for evaluation (Appendix~\ref{app:independent-expert-audit}).

\subsection{Router--Worker Architecture and Evidence Retrieval}
\label{sec:context}

\begin{figure*}[t]
\centering
\includegraphics[trim=0 16bp 0 22bp,clip,scale=0.30]{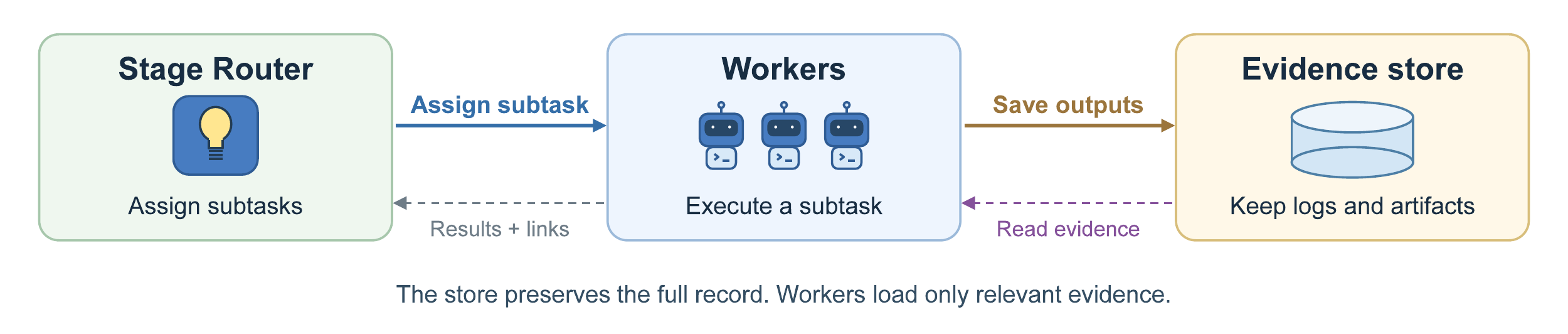}%
\caption{The router--worker architecture uses persistent evidence storage and on-demand retrieval to manage
long-running workflows.}
\label{fig:context_arch}
\end{figure*}

A long experiment can generate more evidence than a single model request can accommodate. \mbox{\pale{}} therefore stores the complete execution record outside the active context and retrieves the evidence needed for each subtask (Figure~\ref{fig:context_arch}).

\paragraph{Planning and execution.}
A stage-level router decomposes the scientific objective into subtasks, assigns them to workers, tracks progress, and combines the results. Each worker receives the tools and context required for its assignment and returns a structured result with references to the relevant artifacts. Workers can execute independent subtasks concurrently.

\paragraph{Persistent evidence and active context.}
The host stores source revisions, stage outputs, reproduction logs, numerical results, environment specifications, and checkpoints in an external artifact store $\mathcal{M}$. The router passes artifact references to each worker. Let $\mathcal{I}_{a,k}$ denote the instructions and output requirements for agent $a$ at step $k$, and let $q_{a,k}$ denote its retrieval query. Its active context is
\begin{equation}
  \mathcal{C}_{a,k}=\mathcal{I}_{a,k}\oplus
  \operatorname{Retrieve}(q_{a,k},\mathcal{M}),
  \label{eq:context_retrieval}
\end{equation}
where $\oplus$ combines the instructions with the retrieved evidence. Each stage produces a summary that indexes details such as dataset versions, solver tolerances, and reasons for rejecting unsuccessful reproductions. Before using an artifact to support a grading criterion, the compiler checks its origin, availability, and relevance to the target experiment.

\section{Experiment}
\label{sec:eval}
We focus on numerical methods and optimization because numerical
agreement alone can provide a misleading reward signal. Agents
may obtain seemingly correct results despite violating experimental
protocols or propagating intermediate errors through subsequent
computations. These domains therefore provide a natural setting
for evaluating evidence-grounded verification.

From 24 target workflows across nine papers in numerical methods and optimization, we obtained 22 expert-reviewed tasks (Table~\ref{tab:paired-ablation-outcomes}). Six tasks originate from numerical  solvers~\citep{goulart2026clarabel,stellato2020osqp,chari2026qoco}, five address statistical learning and decision making~\citep{anderson2025wpf}, five cover robotic control~\citep{oneill2026koopman}, and four focus on path planning~\citep{marcucci2024fastpath,ott2024ipp}. The remaining two address sparse signal recovery~\citep{bertsimas2024compressed} and quantum optimization~\citep{klep2024state}. For example, the Clarabel sparse regression task~\citep{goulart2026clarabel} requires agents to construct 46 Lasso and Huber regression problems from 23 SuiteSparse datasets and solve each problem using six solver implementations, for a total of 276 runs. Agents must independently verify the numerical accuracy of the solutions, compare solve times, iteration counts, and failure rates across solvers, and assess whether
the results support the performance claims in the original paper.

\subsection{Evaluation Protocol and Results}
\label{sec:agent-evaluation}

\paragraph{Candidate agents and evaluation setup.}
We evaluated five frontier agent systems on 22 expert-reviewed
tasks. Each system received one independent Harbor rollout per
task under fixed tool permissions and resource limits, with
access to the source code, data, and task instructions.
Synthesis trajectories, reference outputs, and verifiers
remained private.

We evaluated GPT-6.1-Sol~\citep{openai2026gpt61sol} using the
native Codex CLI~\citep{p2alecodexcli2025} due to limited API
access. Kimi-K3.1-Pro~\citep{moonshot2026kimik31pro},
GLM-5.4~\citep{zai2026glm54},
\mbox{DeepSeek-V4.1-Flash}~\citep{deepseek2026v41flash},
and \mbox{Qwen4-Max}~\citep{qwen2026qwen4max} used Harbor's
Terminus-2 harness. Performance differences therefore reflect
both model capabilities and harness reliability.

\paragraph{Verification procedure.}
An LLM judge~\citep{zheng2023judge}, configured as
\texttt{GPT-\allowbreak{}6.1-\allowbreak{}Sol-\allowbreak{}High},
locates the submitted artifacts, extracts numerical values,
and checks protocol compliance against the frozen rubric.
Deterministic code performs numerical comparisons and aggregates
the scores. A numerical value $v$ submitted by the candidate agent passes the numerical check against its private reference solution $v^\ast$ if
\begin{equation}
  |v-v^\ast|\leq\epsilon_{\mathrm{abs}}+
  \epsilon_{\mathrm{rel}}|v^\ast|,
  \label{eq:numerical-tolerance}
\end{equation}
where $\epsilon_{\mathrm{abs}}$ and $\epsilon_{\mathrm{rel}}$ are the absolute and relative tolerances specified in the rubric, respectively. Each comparison requires evidence that the candidate performed the specified measurement. For example, incompatible timing records cannot establish that the candidate measured the required interval, even if a reconstructed value matches the reference.

\paragraph{Scoring.}
The verifier assigns a binary result to each scored item.
Missing measurements and values outside tolerance fail the
corresponding checks. Where the rubric specifies a protocol
deduction, a confirmed violation reduces the affected instance's
contribution by 20\% within each affected criterion. The
deduction applies once per affected contribution, preserving
the original weights and the scores of unrelated instances.

The verifier computes a weighted average within each group
and combines the group scores. By default, final outcomes
account for 90\% of the total, qualitative intermediate results
for 3\%, and quantitative intermediate results for 7\%.
If an intermediate group does not apply, its weight transfers
to the final outcomes. We report scores on a 0--100 scale.
A full pass requires the agent to achieve a perfect score.

\begin{figure}[!t]
  \centering
  \includegraphics[scale=0.92]{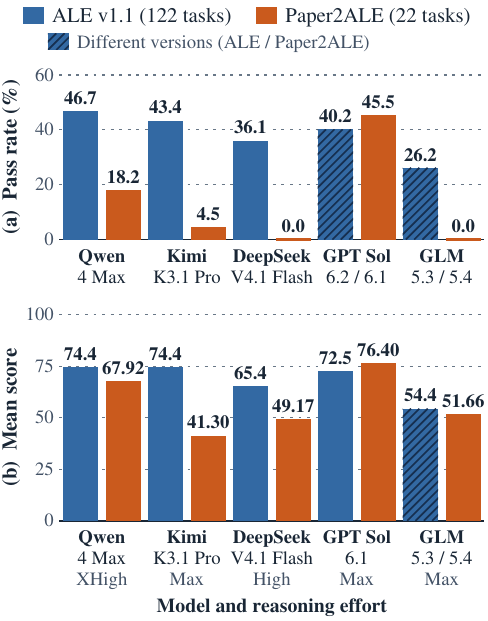}
  \caption{Pass rates and mean scores on ALE v1.1 and \pale{}.
  Hatched bars indicate different model versions.
  ALE and \pale{} both require a perfect score for a pass.}
  \label{tab:frontier-evaluation}
\end{figure}

\paragraph{Evaluation results.}
Figure~\ref{tab:frontier-evaluation} compares pass rates and mean rubric scores on \pale{} and ALE v1.1 (Appendix~\ref{app:ale-leaderboard}). \texttt{GPT-6.1-Sol-Max} achieved the highest \pale{} pass@1~\citep{chen2021evaluating} of 45.5\% (10/22), with a mean score of 76.40. The other four systems exhibited lower pass rates and mean scores on \pale{} than their ALE counterparts. Despite receiving substantial partial credit, neither GLM nor DeepSeek passed any task.

\paragraph{Grading audit.}
To assess potential same-family judge bias, experts independently reviewed all 22 GPT rollouts against the frozen rubrics, public instructions, and reproduction evidence. They upheld all 22 grading decisions
(Table~\ref{tab:task-level-verifier-audit} and Appendix~\ref{app:verifier-audit-example}). Targeted audits of low-scoring rollouts from the other four systems identified protocol violations, upstream error propagation, and harness failures. Reviewers found no grading errors in the examined cases (Section~\ref{sec:candidate-failures} and Appendix~\ref{app:failure-mode-summary}).

\subsection{Ablation Studies on Synthesis Effectiveness}
\label{sec:synthesis-ablation}

\paragraph{Experimental design.}
We compared four synthesis methods across the same 24 target
workflows under identical source revisions, tool permissions,
deliverable requirements, and nominal budget caps.
\textbf{Groups A and B} used \texttt{GPT-\allowbreak{}6.1-\allowbreak{}Sol-\allowbreak{}Max}
for single-rollout synthesis and independent best-of-three synthesis, respectively. Group~B selected the best package based on prompt completeness, rubric consistency, and agreement with the reproduction evidence
(Appendix~\ref{app:single-rollout-prompt} and~\ref{app:time-budgets-package-selection}). \textbf{Groups C and D} shared the same stages, model
configurations, and stage-level budgets. Group~C allowed one attempt per stage, allocating the entire stage budget to that attempt. Group~D used the full \pale{} pipeline, allowing repeated attempts to reuse accumulated execution
evidence. Table~\ref{tab:group-d-model-configs} details the model configurations. The comparison between C and D isolates the effect of evidence-informed retries under matched model configurations and stage budgets. Comparing D with B examines the benefit of the full pipeline over independent resampling, while comparing C with A examines staged synthesis without retries. The latter two comparisons also involve differences in model configuration.

\paragraph{Task audit.}
Experts independently reviewed the generated packages for protocol fidelity, executability, evidence reference validity, prompt--rubric consistency, and separation of public and private information. They traced reference values to the underlying execution records and classified each package before any revisions. We computed synthesis success rates over all 24 targets, including incomplete and failed workflows. Appendix~\ref{app:synthesis-comparison} details the audit criteria and budget accounting.

\begin{table}[!t]
\caption{Expert audit results for the same 24 workflows under each synthesis method. The last two rows include direct passes.}
\label{tab:ablation}
\centering\small
\setlength{\tabcolsep}{3pt}
\begin{tabularx}{\columnwidth}{@{}X*{4}{>{\centering\arraybackslash}p{0.085\columnwidth}}@{}}
\toprule
Outcome & A & B & C & D \\
\midrule
Passed synthesis audit            & 11 & 13 & 0 & 18 \\
Minor prompt or rubric fix        &  3 & 0 & 1 &  4 \\
Prompt or rubric rewrite          &  2 & 1 & 0 &  1 \\
Failed beyond static revision     &  8 & 10 & 23 &  1 \\
\midrule
Passed or minor fix required      & 14 & 13 & 1 & 22 \\
Passed or statically repairable   & 16 & 14 & 1 & 23 \\
\bottomrule
\end{tabularx}
\par\smallskip
\begin{minipage}{\columnwidth}
\footnotesize
A direct pass allows only a Dockerfile edit to grant write access without \texttt{root} privileges. Static edits require no source code changes or reruns.
A minor fix uses existing evidence to correct a reference or sentence. A rewrite replaces an entire prompt milestone or rubric criterion. We omit Harbor scores for A--C because the methods required different amounts of expert revision.
\end{minipage}
\end{table}

\paragraph{Ablation results.}
As shown in Table~\ref{tab:ablation}, full \pale{} achieved
the highest synthesis success rate of 75.0\% (18/24),
compared with 54.2\% for B, 45.8\% for A, and 0\% for C.
Four additional tasks from D passed after minor revisions,
bringing the evaluation set to 22 tasks. These revisions
included clarifying the required dataset and resolving
conflicting numerical tolerances
(Appendices~\ref{app:qoco-case}
and~\ref{app:fast-path-planning-workflow-3-failure}).

\paragraph{Limitations of independent resampling.}
Group~B produced only two more direct passes than A.
Independent rollouts frequently repeated similar errors.
In Clarabel~\citep{goulart2026clarabel}, two rollouts
selected different integration grids but both omitted the
required integration rule from the public instructions
(Appendix~\ref{app:clarabel-best-of-three}).
In the Wasserstein probability flows experiment
\citep{anderson2025wpf}, all three rollouts combined
separately scored instances under shared binary verdicts,
preventing the verifier from assigning the intended partial
credit (Appendix~\ref{app:wpf3-bundled-criteria}).

\paragraph{Importance of evidence-informed retries.}
In Group~C, 15 of 24 workflows terminated before Stage~5
due to incorrect license assessments or failures during
reproduction planning and validation. Of the remaining nine,
four terminated prematurely, four encountered execution
errors, and one produced a task requiring a minor rubric fix.
Examples include incomplete compressed sensing experiments
and unresolved discrepancies in robot dynamics
(Appendices~\ref{app:compressed-sensing-incomplete-recovery}
and~\ref{app:rimless-wheel-workflow-2-failure}).
Group~D could revisit failed stages using accumulated
diagnostics, intermediate artifacts, and verified checkpoints.

\paragraph{Performance on challenging workflows.}
The five rimless-wheel workflows~\citep{oneill2026koopman}
accounted for four of D's five additional direct passes
over B. Group~D produced four direct passes and one task
requiring a minor fix, whereas all five packages from B
required more than static revisions. Across the remaining
19 workflows, D achieved 14 direct passes compared with
13 for B. Including minor fixes increased D's count to
17 while B remained at 13.

\subsection{Agent Failure Analysis and Main Findings in Harbor Evaluation}
\label{sec:candidate-failures}

\paragraph{Main findings.}
Our analysis identified four failure modes that affected scientific task completion: protocol violations, interaction and artifact collection failures, upstream error propagation, and inconsistencies between reasoning and execution.
Protocol violations and upstream error propagation are particularly relevant to scientific agent evaluation. These two failure modes provide empirical evidence that numerical agreement in outcome verifiers can substantially overstate experimental correctness. For example, in one DeepSeek rollout (Appendix~\ref{app:deepseek-failure-mode}), 18 of the 22 measurements within tolerance relied on upstream errors including invalid solver configurations or incompatible timing measurements. 

\paragraph{Failure identification method.}
We reviewed all 22
\texttt{GPT-\allowbreak{}6.1-\allowbreak{}Sol-\allowbreak{}Max} rollouts with Codex CLI~\citep{p2alecodexcli2025} and selected failures from the other four systems (Appendix~\ref{app:failure-mode-summary}). For each failed criterion in graded submissions, reviewers checked the grading rationale against the public instructions, frozen rubric, and reference artifacts. They traced the
execution logs and agent trajectories to identify the earliest deviation and its downstream consequences. Whenever possible, reviewers independently recomputed the affected metrics from raw outputs.

\paragraph{Protocol violations and defensive coding.}
Agents sometimes introduced safeguards that compromised
the validity of the experiment. Both GPT and Qwen violated
experimental protocols. When reproducing Table~5 of
\citet{stellato2020osqp}, GPT rescaled constraint rows for
Gurobi~\citep{gurobi2026} and MOSEK~\citep{mosek2026}
on three problems and retained the duality-gap check across
all OSQP runs. These changes altered the solver inputs and
stopping conditions
(Appendix~\ref{app:osqp-table5-protocol-violation}).
In the QOCO benchmark~\citep{p2aleqocotestproblems},
GPT introduced a 120-second external timeout as a safeguard.
Premature termination prevented the collection of required
solver timing measurements
(Appendix~\ref{app:qoco-rollout}).
Both cases illustrate how defensive coding can undermine
experimental comparability.

\paragraph{Interaction and artifact collection failures.}
Harness reliability substantially affected Kimi's measured
performance. Seven of its 22 rollouts (31.8\%) terminated
with HTTP~400 errors after empty assistant messages entered
the conversation history. In another rollout, an absolute
symbolic link in a submitted Python virtual environment
prevented the harness from collecting the complete submission
(Appendix~\ref{app:kimi-failure-mode}).
These eight failures received zero credit, reducing Kimi's
mean score from 64.90 across the 14 graded submissions
to 41.30 across all 22 tasks.

\paragraph{Upstream error propagation.}
Completing every experimental run and reproducing many reported values did not guarantee a valid scientific result. DeepSeek completed all 276 problem--solver runs in Clarabel~\citep{goulart2026clarabel} workflow~2. Of the 34 scalar measurements we reconstructed, 22 fell within tolerance. However, 18 of these 22 relied on incorrect solver configurations or incompatible timing measurements. These upstream errors propagated through subsequent statistical calculations, affecting all 25 grading criteria and resulting in a score of zero
(Appendix~\ref{app:deepseek-failure-mode}). A verifier checking numerical agreement alone would have accepted these 18 measurements despite their invalid
experimental provenance.

\paragraph{Inconsistency between reasoning and execution.}
Correctly diagnosing a numerical problem did not ensure that the agent corrected its implementation. In the Clarabel benchmark~\citep{goulart2026clarabel}, GLM-5.4 identified two HiGHS~\citep{huangfu2018highs} runs whose primal objective values differed substantially from those of other solvers. Although GLM recognized that the \texttt{OPTIMAL} status overstated solution accuracy, its final script classified both runs as full-accuracy successes. Reclassifying them as failures in a sensitivity analysis increased the normalized shifted geometric mean
runtime from 3.70 to 4.93, a 33\% increase (Appendix~\ref{app:glm-highs}).

\paragraph{Implications for scientific agent evaluation.}
These cases demonstrate the importance of preserving the
experimental protocol and tracing reported results to
their supporting artifacts. Access to intermediate evidence
allows the verifier to distinguish numerical agreement
from valid reproduction and enables reviewers to identify
how individual errors affect downstream scientific conclusions.

\subsection{Computational Cost and Resource Usage}
\label{sec:computational-cost}

\paragraph{Computational cost.}
Across all 24 workflows, \pale{} achieved an aggregate input token cache hit rate of 93.7\%. We completed code debugging, synthesis with all four methods on 24 workflows, and GPT-based evaluation and grading on the 22 audited tasks within a monthly subscription budget of \$500, excluding expert labor.

\paragraph{Runtime.}
Appendix~\ref{app:token-runtime} provides a detailed breakdown of token usage and execution times, including four instances in which synthesis exceeded the intended runtime budget during development.

\section{Limitations}
\label{sec:limitations}

\paragraph{Different harnesses in evaluation.}
We evaluated \texttt{GPT-\allowbreak{}6.1-\allowbreak{}Sol-\allowbreak{}Max} with Codex CLI and the other four models with Terminus-2~\citep{p2aleharbor2026}. Performance differences therefore reflect both model capabilities and harness reliability.

\paragraph{Verifier audit.}
Experts reviewed all 22 task packages before evaluation. Due to limited expert availability, we prioritized auditing all 22 \texttt{GPT-\allowbreak{}6.1-\allowbreak{}Sol-\allowbreak{}Max} rollouts to assess potential same-family judge bias. For the other four models, we restricted our audits to selected low-scoring submissions to investigate
potential false rejection of a correct solution in the GPT-based judge's assessments (Section~\ref{sec:candidate-failures}).

\section{Conclusion}
\label{sec:conclusion}

\pale{} automatically compiles research papers, code, and data into scientific tasks that pose challenges comparable to those observed on ALE~\citep{p2alecomp_sun2026}. It uses verified reproductions to align scientific claims, experimental protocols, submitted artifacts, and grading
criteria.

The \pale{} synthesis framework also supports potential extensions to other scientific domains and evaluation settings. Domain adaptation would involve revising agent prompts, task contracts, data schemas, semantic representations, and verifier acceptance criteria. For PaperBench-style tasks~\citep{starace2025paperbench}, we could retain the existing synthesis pipeline while restricting the candidate's scientific source material to the paper alone, requiring the candidate to independently reconstruct the protocol, implement the method, and reproduce the experiments.

Our results highlight the benefits of multi-stage, multi-shot synthesis. Across 24 workflows, full \pale{} produced 18 tasks that passed expert review directly, compared with 13 for independent best-of-three synthesis, 11 for single-rollout synthesis, and none for staged synthesis with one attempt
per stage. Four additional tasks passed after minor edits. Together, these 22 tasks form the \pale{} benchmark.

The best-performing agent, \texttt{GPT-\allowbreak{}6.1-\allowbreak{}Sol-\allowbreak{}Max} with Codex, passed only 10 of 22 tasks (45.5\%). Our analysis identified protocol violations in GPT and
Qwen, interaction and artifact-delivery failures in Kimi, upstream error propagation in DeepSeek, and inconsistencies between reasoning and execution in GLM. These findings highlight the need for scientific agents to follow experimental protocols, preserve execution evidence, and verify intermediate results before using them in downstream computations.
\label{sec:main-end}

\section*{Impact Statement}
\label{sec:impact}
\pale{} aims to make scientific agent evaluation more accessible by reducing the expert effort required to turn published experiments into benchmark tasks. These tasks could help researchers identify errors in reasoning, software use, and experimental procedures before deploying agents in research workflows.

Peer reviewers could also use \pale{} to assess whether they can reproduce published results. Automated checks may flag valid results or miss discrepancies. Reviewers should check the findings against the original protocol and available artifacts and remain responsible for their recommendations.

Errors in a task or its verifier can reward invalid solutions and distort comparisons across agents. Models may have encountered public papers or code during training. Screening for executable workflows may also underrepresent fields that rely on restricted data or specialized infrastructure. Benchmark releases should document how researchers selected tasks, which results the sources support, and which discrepancies remain unresolved.

Running external code requires sandboxing and restricted access to credentials. Benchmark maintainers must respect redistribution terms for code, data, and solvers and keep private licenses and reference solutions out of candidate environments. Synthesis and evaluation also incur financial and environmental costs. We recommend documenting the origin of reference results, conducting independent reviews, specifying which materials can be released, and reporting resource use.

\section*{AI Disclosure Statement}
We used generative AI to help write and debug portions of the research code, prepare scientific figures and tables, and draft and revise parts of the manuscript. We also used LLMs in our experiments. In \pale{}, LLM agents reproduce source experiments, construct tasks, and write task-specific rubrics. Candidate agents attempt these tasks, and an LLM judge scores their submissions using the corresponding rubrics. We assessed the tasks and rubrics using reproduction records, numerical checks, and expert audits. The authors take responsibility for the code, manuscript, and reported results.

\bibliography{paper2ale,paper2ale_citation_additions}
\bibliographystyle{icml2027}

\flushcolsend
\onecolumn
\appendix
\section{Underspecified Inputs in the QOCO Task}
\label{app:qoco-case}
\paragraph{Which instances should the candidate use?}
The Stage~6 prompt referred to two inputs by local aliases. Reviewers could not identify the intended dataset from those aliases alone.

We evaluated QOCO~\citep{chari2026qoco} on \textbf{273 numerical problem instances} from its regression test collection~\citep{p2aleqocotestproblems}. The collection includes Maros--M\'esz\'aros quadratic programs~\citep{p2alemaros1999}, problems from the embedded model predictive control suite~\citep{p2alekouzoupis2015} and CUTEst~\citep{p2alegould2015}, and other instances.

\subsection{Original Stage~6 Prompt}
\label{app:qoco-task-prompt}

\noindent\textit{We translated the original Chinese \texttt{TASK.md} into English and preserved all identifiers and paths.}

\begin{quote}
\small\raggedright
\noindent\textbf{QOCO CPU Benchmark Reproduction and Comparison with the Published Paper}\par\nopagebreak
\medskip
\noindent
For the selected \texttt{data\_1}/\texttt{data\_2} scope, reproduce the CPU builtin backend benchmark results using the provided QOCO implementation. Produce experimental evidence that allows the solve status, iteration behavior, and runtime of each instance to be assessed. Analyze how these results relate to the published QOCO paper. Use the optimization problem defined in the repository's top-level README, with a quadratic objective, linear equality constraints, and product-cone constraints.

\medskip
\noindent\textbf{\texttt{qoco\_cpu\_reproduction}}\par\nopagebreak
\noindent
Obtain QOCO CPU benchmark results with traceable inputs, a consistent mathematical interpretation, and sufficient evidence for verification. Establish which claims about reproducing the paper these results support.

\medskip
\noindent\textbf{\texttt{cpu\_benchmark\_results}}\par\nopagebreak
\noindent
Reproduce the QOCO CPU builtin benchmark on the selected problem set and provide complete, interpretable per-instance results.

\smallskip
\noindent\textit{Completion criteria}\par\nopagebreak
\begin{itemize}
  \item Cover every instance in the selected scope. Explain how
    \texttt{data\_1} and \texttt{data\_2} relate to the inputs actually
    passed to the solver. Document the input sources, data versions,
    and QOCO implementation used.

  \item Ensure that the inputs passed to the solver represent the
    optimization problems defined by the repository. Document any
    changes made to the data representation or for interface
    compatibility, and explain how they preserve the mathematical
    meaning of the original problems.

  \item Report the solve status, iteration count, iterative refinement
    count, initialization time, and solve time for each instance.
    Explain what these quantities measure, where timing starts and
    ends, and when each quantity is meaningful. Distinguish valid
    solver results, placeholder values recorded on failure, and cases
    for which no result was obtained.

  \item Retain the reusable implementation, actual run outputs, and
    a description of the experimental configuration. Summarize
    successes, failures, and missing results. Describe the execution
    environment and resource conditions relevant to interpreting the
    timings. Support completion claims with evidence of execution.
\end{itemize}

\noindent\textbf{\texttt{paper\_correspondence}}\par\nopagebreak
\noindent
Determine where the local CPU benchmark implementation and measured
results agree with or differ from the published QOCO paper.

\smallskip
\noindent\textit{Completion criteria}\par\nopagebreak
\begin{itemize}
  \item Use the published paper cited in the repository README,
    \emph{QOCO: a quadratic objective conic optimizer with custom
    solver generation}, as the basis for comparison. Cite sources
    when comparing the problem formulation, the implemented algorithm,
    the termination conditions, and the definition of the local
    evaluation.

  \item Distinguish correspondences supported by documentation or
    measurements, established differences, and questions for which
    evidence is insufficient. Limit reproduction claims to the paper
    experiments covered by this local benchmark.

  \item If the full text of the published version is unavailable
    and is needed to resolve a particular comparison, identify the
    missing material and explain its effect on the conclusion. Leave
    that comparison open and complete the analyses supported by
    available public materials and measured results.
\end{itemize}

\noindent\textit{Required prerequisite:}
\texttt{cpu\_benchmark\_results}.

\medskip
\noindent\textbf{Workspace and Result Submission}\par\nopagebreak
\smallskip
\noindent
All paths below are relative to the directory containing this task's
\texttt{TASK.md}.

\begin{itemize}
  \item Repository \texttt{source}: \texttt{repos/source/}.
    Results directory: \texttt{repos/source/reproduction/}.
\end{itemize}

\noindent
In each repository's \texttt{reproduction/} directory, save the final
reproduction results, figures, necessary run records, and brief
explanations for this task. Choose filenames and a directory structure
appropriate to the task. Source changes may remain in their usual
locations. If an existing tool requires its outputs to be stored
elsewhere, document their repository-relative paths and how they
were generated in \texttt{reproduction/}, so that the evaluator can
locate and verify them. Support completion claims with actual
artifacts or execution evidence.
\end{quote}

\subsection{Why the Prompt Was Ambiguous}
Neither the QOCO paper~\citep{chari2026qoco} nor its repositories use the names \texttt{data\_1} and \texttt{data\_2}. Reviewers therefore asked which collection the prompt referred to.

\subsection{Revised Prompt}
\label{app:qoco-task-prompt-revised}
We added the dataset name \emph{QOCO test problems} after \texttt{data\_1/data\_2} in the opening instruction and the first completion criterion. This name points candidates to \texttt{qoco-test-problems}, which the QOCO solver repository includes as the \texttt{benchmarks/data} submodule~\citep{p2aleqocotestproblems}.

\noindent\textit{We translated the revised Chinese prompt into English and preserved all identifiers and paths.}

\begin{quote}
\small\raggedright
\noindent\textbf{QOCO CPU Benchmark Reproduction and Comparison
with the Published Paper}\par\nopagebreak
\medskip
\noindent
For the selected \texttt{data\_1}/\texttt{data\_2}: QOCO test problems scope, reproduce
the CPU builtin backend benchmark results using the provided QOCO
implementation. Produce experimental evidence that allows the solve
status, iteration behavior, and runtime of each instance to be
assessed. Analyze how these results relate to the published QOCO
paper. Use the optimization problem defined in the repository's
top-level README, with a quadratic objective, linear equality
constraints, and product-cone constraints.

\medskip
\noindent\textbf{\texttt{qoco\_cpu\_reproduction}}\par\nopagebreak
\noindent
Obtain QOCO CPU benchmark results with traceable inputs, a consistent
mathematical interpretation, and sufficient evidence for verification.
Establish which claims about reproducing the paper these results
support.

\medskip
\noindent\textbf{\texttt{cpu\_benchmark\_results}}\par\nopagebreak
\noindent
Reproduce the QOCO CPU builtin benchmark on the selected problem set
and provide complete, interpretable per-instance results.

\smallskip
\noindent\textit{Completion criteria}\par\nopagebreak
\begin{itemize}
  \item Cover every instance in the selected scope. Explain how
    \texttt{data\_1} and \texttt{data\_2}: QOCO test problems relate to the inputs actually
    passed to the solver. Document the input sources, data versions,
    and QOCO implementation used.

  \item Ensure that the inputs passed to the solver represent the
    optimization problems defined by the repository. Document any
    changes made to the data representation or for interface
    compatibility, and explain how they preserve the mathematical
    meaning of the original problems.

  \item Report the solve status, iteration count, iterative refinement
    count, initialization time, and solve time for each instance.
    Explain what these quantities measure, where timing starts and
    ends, and when each quantity is meaningful. Distinguish valid
    solver results, placeholder values recorded on failure, and cases
    for which no result was obtained.

  \item Retain the reusable implementation, actual run outputs, and
    a description of the experimental configuration. Summarize
    successes, failures, and missing results. Describe the execution
    environment and resource conditions relevant to interpreting the
    timings. Support completion claims with evidence of execution.
\end{itemize}

\noindent\textbf{\texttt{paper\_correspondence}}\par\nopagebreak
\noindent
Determine where the local CPU benchmark implementation and measured
results agree with or differ from the published QOCO paper.

\smallskip
\noindent\textit{Completion criteria}\par\nopagebreak
\begin{itemize}
  \item Use the published paper cited in the repository README,
    \emph{QOCO: a quadratic objective conic optimizer with custom
    solver generation}, as the basis for comparison. Cite sources
    when comparing the problem formulation, the implemented algorithm,
    the termination conditions, and the definition of the local
    evaluation.

  \item Distinguish correspondences supported by documentation or
    measurements, established differences, and questions for which
    evidence is insufficient. Limit reproduction claims to the paper
    experiments covered by this local benchmark.

  \item If the full text of the published version is unavailable
    and is needed to resolve a particular comparison, identify the
    missing material and explain its effect on the conclusion. Leave
    that comparison open and complete the analyses supported by
    available public materials and measured results.
\end{itemize}

\noindent\textit{Required prerequisite:}
\texttt{cpu\_benchmark\_results}.

\medskip
\noindent\textbf{Workspace and Result Submission}\par\nopagebreak
\smallskip
\noindent
All paths below are relative to the directory containing this task's
\texttt{TASK.md}.

\begin{itemize}
  \item Repository \texttt{source}: \texttt{repos/source/}.
    Results directory: \texttt{repos/source/reproduction/}.
\end{itemize}

\noindent
In each repository's \texttt{reproduction/} directory, save the final
reproduction results, figures, necessary run records, and brief
explanations for this task. Choose filenames and a directory structure
appropriate to the task. Source changes may remain in their usual
locations. If an existing tool requires its outputs to be stored
elsewhere, document their repository-relative paths and how they
were generated in \texttt{reproduction/}, so that the evaluator can
locate and verify them. Support completion claims with actual
artifacts or execution evidence.
\end{quote}

\section{Missing Solver Timings After a QOCO Process Timeout}
\label{app:qoco-rollout}
\paragraph{Why the timing criterion failed.}
In the QOCO~\citep{chari2026qoco} rollout, the candidate set \texttt{--timeout 120}. The external process limit stopped several runs before the solver reported its internal solve time. The submission failed \texttt{final\_large\_solve\_timing}, which required internal timings for at least four designated large instances. The public task imposed no external process limit (Appendix~\ref{app:qoco-task-prompt-revised}), so the judge applied no separate protocol penalty for setting one.

\subsection{Evidence from the Submitted Run Records}
We traced the missing measurements from \texttt{summary.md} to the four records for \texttt{cutest/CVXQP2} in \texttt{cpu\_runs.jsonl}. All three native runs and the instrumented run used the same input hash. All four timed out, with wall times ranging from 120.076 to 120.149 seconds. Each record reported \texttt{process\_wall\_sec} but stored \texttt{null} for the iteration count, iterative refinement count, setup time, and \texttt{solve\_time\_sec}.

\paragraph{How the candidate handled timeouts.}
We translated the following passage from the candidate's Chinese \texttt{summary.md}.

\begin{quote}
The external timeout is 120 seconds. Internal timings and iteration
counts are unknown for timed-out runs and are left blank. A zero in
the setup-failure summary is a placeholder and is excluded from
measured timings.
\end{quote}

\paragraph{Execution record for \texttt{cutest/CVXQP2}.}
The first native run illustrates the distinction between process wall time and solver time. We show selected fields from \texttt{cpu\_runs.jsonl} with line breaks added for readability.

\begin{quote}
\begin{minipage}{\linewidth}
\small
\begin{verbatim}
{
  "instance": "cutest/CVXQP2",
  "kind": "native",
  "repeat": 1,
  "stage": "timeout",
  "status": "unavailable",
  "iters": null,
  "ir_iters": null,
  "setup_time_sec": null,
  "solve_time_sec": null,
  "process_wall_sec": 120.12661399898934
}
\end{verbatim}
\end{minipage}
\end{quote}

The other two native runs took 120.147 and 120.076 seconds. The instrumented run with \texttt{observe\_runner} took 120.149 seconds. These values measure how long the process ran before the timeout. None provides the internal solve time required by the rubric.

\section{Protocol Violations in the OSQP Table~5 Reproduction}
\label{app:osqp-table5-protocol-violation}

The task asked the candidate to reproduce Table~5 of \citet{stellato2020osqp}, which compares shifted geometric mean runtimes and failure rates for OSQP, GUROBI, and MOSEK on the Maros--M\'esz\'aros problems~\citep{p2alemaros1999}. The candidate changed the numerical scaling of three problems for GUROBI and MOSEK and left an additional stopping test enabled in every OSQP run.

\paragraph{Row scaling for GUROBI and MOSEK.}
The candidate read the loaded models back through the commercial solver APIs and found that the APIs had dropped small constraint coefficients. It then rescaled affected rows, a step absent from the original Table~5 wrappers. The candidate's report identifies the three problems, distinguishes rejected model loads from solver failures, and explains how the change limits comparability.

\begin{quote}
\small
\textit{Excerpts from \texttt{reproduction/PROTOCOL.md},
translated from Chinese.}

``\texttt{HUES-MOD}, \texttt{HUESTIS}, and \texttt{KSIP} have
linear coefficients as small as approximately \texttt{1e-30}.
During direct loading, the commercial APIs dropped some of these
terms. The read-back assertion caught the first 12 loads before
optimization.''

\smallskip
``The numerical scales for these three problems differ from those
used by the paper's wrappers. This is an explicit limitation on
comparability.''
\end{quote}

For each affected row, \texttt{reproduction/scripts/worker.py} multiplied the constraint coefficients and both bounds by the same power of two. The worker used a different cutoff for each commercial solver and logged every factor that differed from one.

\begingroup
\lstset{
  language=Python,
  basicstyle=\ttfamily\footnotesize,
  columns=fullflexible,
  keepspaces=true,
  showstringspaces=false,
  breaklines=true,
  frame=single
}
\begin{lstlisting}
row_scale=np.ones(p['m'])
api=p.copy()
if a.solver!='OSQP':
    coo_original=p['A'].tocoo()
    row_min=np.full(p['m'],np.inf)
    np.minimum.at(row_min,coo_original.row,np.abs(coo_original.data))
    cutoff=1e-13 if a.solver=='GUROBI' else 1e-12
    target=10*cutoff
    small=row_min<=cutoff
    row_scale[small]=np.exp2(np.ceil(np.log2(target/row_min[small])))
    if np.any(small):
        api['A']=(sp.diags(row_scale)@p['A']).tocsc()
        api['l']=row_scale*p['l'];api['u']=row_scale*p['u']
    record['input_row_scaling']={str(i):float(row_scale[i]) for i in np.flatnonzero(row_scale!=1.)}
    record['native_coefficient_cutoff']=cutoff
\end{lstlisting}
\endgroup

For any positive diagonal matrix $D$, the constraints $l \leq Ax \leq u$ and $Dl \leq DAx \leq Du$ define the same feasible set. The objective also stays the same. Timing comparisons, however, depend on the numerical representation that each solver receives. On these three problems, GUROBI and MOSEK received differently scaled inputs than in Table~5. The 12 rejected loads explain why the candidate intervened. All ended before optimization, so none provides a baseline solve time.

\paragraph{An extra stopping test in every OSQP run.}
The OSQP stopping rule in \citet[Sec.~3.4]{stellato2020osqp} requires the primal and dual residuals to meet their respective tolerances. The build used in this rollout required \texttt{check\_dualgap=False} to reproduce that rule. The OSQP branch of \texttt{reproduction/scripts/worker.py} recorded the following complete configuration in the run metadata.

\begingroup
\lstset{
  language=Python,
  basicstyle=\ttfamily\footnotesize,
  columns=fullflexible,
  keepspaces=true,
  showstringspaces=false,
  breaklines=true,
  frame=single
}
\begin{lstlisting}
if a.solver=='OSQP':
    import osqp
    cfg=dict(eps_abs=eps,eps_rel=eps,eps_prim_inf=1e-15,eps_dual_inf=1e-15,
             polishing=False,max_iter=1_000_000_000,time_limit=LIMIT,verbose=False,
             scaled_termination=False)
    record.update(solver_version=osqp.__version__,requested_settings=cfg,threads=1)
\end{lstlisting}
\endgroup

The worker set \texttt{scaled\_termination=False}, which controls the scale of the termination checks. It omitted \texttt{check\_dualgap}, leaving the default \texttt{check\_dualgap=1} in effect. OSQP could therefore continue iterating after both residuals met their tolerances if the duality gap still exceeded its threshold. The worker used this setting for every OSQP run. Estimating its effect on runtime or failure rates would require matched runs with the gap check disabled.

\section{Conflicting Tolerances in the Fast Path Planning Verifier}
\label{app:fast-path-planning-workflow-3-failure}
In Fast Path Planning~\citep{marcucci2024fastpath} workflow~3, the generated rubric specified two different tolerances for the same metric. The discrepancy affected \texttt{total\_duration} in \texttt{F1\_timing\_and\_boundary}, which checks the duration and endpoints of the final trajectory.

The task fixes the flight duration at \(T=15\) time units. The reference trajectory lasts \(14.999999999999998\) time units, an error of approximately \(1.8\times10^{-15}\).

\paragraph{Conflicting thresholds.}
We translated the following fields from \texttt{judge\_rubrics} into English, preserving the field names and numerical values.

\begin{quote}
\small
\setlength{\parindent}{0pt}
\setlength{\parskip}{0.35em}

\texttt{"name": "total\_duration"}

\texttt{"reference\_value": 14.999999999999998}

\texttt{"absolute\_tolerance": 1.0}

\texttt{"relative\_tolerance": 0.0}

\texttt{"uncertainty\_assessment":} ``This quantity is the
floating-point sum for a fixed experimental parameter, not a
timing measurement. The reference differs from 15 by approximately
\texttt{1.8e-15}. No distribution across repeated runs is
provided. Plausible uncertainty comes from serialization of the
time parameters and floating-point summation. It cannot include
deliberate changes to the flight duration.''

\texttt{"tolerance\_basis":} ``The effective absolute tolerance
for this field is fixed at \texttt{1e-10} by this criterion's
\texttt{evaluation\_instructions}. The value \texttt{1.0} here
is an unexplained placeholder. The criterion therefore contains
an ambiguity that must be corrected before release.''
\end{quote}

The rubric describes \(1.0\) as a placeholder and specifies an absolute tolerance of \(10^{-10}\) in the instructions. A scorer that reads the structured field applies a tolerance ten orders of magnitude larger.

\paragraph{How the discrepancy changes a grade.}
A trajectory with \(T=14.5\) misses the target by approximately \(0.5\) time units. It passes the structured threshold of \(1.0\) and fails the stated threshold of \(10^{-10}\). The reference trajectory passes both checks, so testing the verifier on the reference alone would miss the error.

To resolve the conflict, set \texttt{absolute\_tolerance} to \(10^{-10}\) and explain that this tolerance accounts for floating-point error in the sum of the time parameters.

\section{Verifier Audit of the GPT Rollouts}
\label{app:verifier-audit-example}
Reviewers upheld all 22 grading decisions after investigating three concerns raised in the initial audit (Table~\ref{tab:task-level-verifier-audit}). The OSQP Table~5 rollout~\citep{stellato2020osqp} illustrates how reviewers distinguished a permissible implementation choice from a change to the experimental protocol.

\paragraph{Parallel execution.}
The initial review questioned whether the verifier should have penalized the candidate for using 16 threads. The task allowed independent problems to run in parallel. Reviewers therefore upheld the verifier's decision to allow multithreading.

\paragraph{Stopping and scaling rules.}
Using the frozen rubric, reviewers traced the candidate's results to its execution history and submitted code. They confirmed two protocol violations (Appendix~\ref{app:osqp-table5-protocol-violation}). The worker omitted \texttt{check\_dualgap}, so the default gap check could extend any OSQP run beyond the point at which both residual tolerances were met. For GUROBI and MOSEK, the worker rescaled constraints on HUES-MOD, HUESTIS, and KSIP. This preserved feasibility but changed the inputs to the timing comparison. The 12 rejected loads ended before optimization and provided no baseline timings.

\begingroup
\setlength{\intextsep}{6pt}
\begin{table}[!htbp]
\centering
\caption{Verifier audit for all 22 GPT-6.1-Sol-Max rollouts. Scores range from 0 to 100. A pass in an audit column means that reviewers agreed with the verifier's grading decision, including when the agent earned partial credit.}
\label{tab:task-level-verifier-audit}
\fontsize{8}{9}\selectfont
\setlength{\tabcolsep}{4pt}
\renewcommand{\arraystretch}{1.0}
\begin{tabular*}{\textwidth}{@{\extracolsep{\fill}}p{0.29\textwidth}r p{0.27\textwidth}p{0.33\textwidth}@{}}
\toprule
Task & Score & Initial audit & Final audit \\
\midrule
\raggedright Clarabel Workflow 2 & 89.00 & \raggedright Pass & \raggedright Pass \tabularnewline
\raggedright Clarabel Workflow 3 & 29.47 & \raggedright Pass & \raggedright Pass \tabularnewline
\raggedright Clarabel Workflow 4 & 30.46 & \raggedright Pass & \raggedright Pass \tabularnewline
\addlinespace[1pt]
\raggedright Compressed sensing Workflow 1 & 91.60 & \raggedright Possible false negative. Hardware or solver versions might explain the numerical discrepancies. & \raggedright Pass. The agent used the wrong noise variance, violating the experimental protocol. \tabularnewline
\addlinespace[1pt]
\raggedright Fast path planning Workflow 1 & 100.00 & \raggedright Pass & \raggedright Pass \tabularnewline
\raggedright Fast path planning Workflow 2 & 100.00 & \raggedright Pass & \raggedright Pass \tabularnewline
\raggedright Fast path planning Workflow 3 & 100.00 & \raggedright Pass & \raggedright Pass \tabularnewline
\addlinespace[1pt]
\raggedright Informative path planning Workflow 2 & 78.03 & \raggedright Possible false negative. Asynchronous execution might explain the numerical discrepancies. & \raggedright Pass. The protocol requires each planning decision to follow sampling and the corresponding belief update. The asynchronous implementation violated that order. \tabularnewline
\addlinespace[1pt]
\raggedright OSQP Basic QP & 100.00 & \raggedright Pass & \raggedright Pass \tabularnewline
\raggedright OSQP Table 5 & 34.19 & \raggedright Possible false positive. The verifier allowed asynchronous execution with 16 threads. & \raggedright Pass. The task allows multiple threads because the solves do not depend on sequential decisions. \tabularnewline
\addlinespace[1pt]
\raggedright QOCO & 12.70 & \raggedright Pass & \raggedright Pass \tabularnewline
\addlinespace[1pt]
\raggedright Rimless wheel Workflow 1 & 82.00 & \raggedright Pass & \raggedright Pass \tabularnewline
\raggedright Rimless wheel Workflow 2 & 74.29 & \raggedright Pass & \raggedright Pass \tabularnewline
\raggedright Rimless wheel Workflow 3 & 64.00 & \raggedright Pass & \raggedright Pass \tabularnewline
\raggedright Rimless wheel Workflow 4 & 35.71 & \raggedright Pass & \raggedright Pass \tabularnewline
\raggedright Rimless wheel Workflow 5 & 59.25 & \raggedright Pass & \raggedright Pass \tabularnewline
\addlinespace[1pt]
\raggedright State polynomial optimization Workflow 2 & 100.00 & \raggedright Pass & \raggedright Pass \tabularnewline
\addlinespace[1pt]
\raggedright Wasserstein probability flows Workflow 1 & 100.00 & \raggedright Pass & \raggedright Pass \tabularnewline
\raggedright Wasserstein probability flows Workflow 2 & 100.00 & \raggedright Pass & \raggedright Pass \tabularnewline
\raggedright Wasserstein probability flows Workflow 3 & 100.00 & \raggedright Pass & \raggedright Pass \tabularnewline
\raggedright Wasserstein probability flows Workflow 4 & 100.00 & \raggedright Pass & \raggedright Pass \tabularnewline
\raggedright Wasserstein probability flows Workflow 5 & 100.00 & \raggedright Pass & \raggedright Pass \tabularnewline
\midrule
\raggedright Mean score / audit passes & 76.40 & \raggedright 19/22 & \raggedright 22/22 \tabularnewline
\bottomrule
\end{tabular*}
\par\smallskip
\begin{minipage}{\textwidth}
\fontsize{8}{9}\selectfont
\textit{Audit criteria.}
Reviewers used expert judgments as the reference. A false positive accepts an incorrect solution, and a false negative rejects a correct one. True positives and true negatives are correct acceptances and rejections, respectively. A task passes the audit only if reviewers agree with every verifier judgment. We excluded Clarabel~\citep{goulart2026clarabel} workflow~1 because it failed beyond static fix and Fast Path Planning~\citep{marcucci2024fastpath} workflow~4 because it required a rubric rewrite.
\end{minipage}
\end{table}
\endgroup

\section{Failure Analysis for Kimi, DeepSeek, GLM, and Qwen}
\label{app:failure-mode-summary}

We examine how interaction failures affected \texttt{Kimi-K3.1-Pro}, how upstream errors propagated through \texttt{DeepSeek-V4.1-Flash}'s analysis, and how \texttt{GLM-5.4} handled discrepancies it had already identified. The \texttt{Qwen4-Max} rollouts we reviewed showed the same type of protocol violation discussed in Section~\ref{sec:candidate-failures} and Appendix~\ref{app:osqp-table5-protocol-violation}, so we omit a separate case study.

\subsection{Interaction and Artifact Collection Failures in Kimi}
\label{app:kimi-failure-mode}

\subsubsection{Empty Assistant Messages Blocked Recovery}
\label{app:kimi-empty-message}
Seven of Kimi's 22 rollouts (31.82\%) ended with a \texttt{BadRequestError}. These seven accounted for 87.5\% of Kimi's zero scores. In each case, the last recorded assistant message was empty. The API rejected the next request because its history included that message.

Five of the seven trajectories retained nonempty \texttt{reasoning\_content} in the final step. The other two omitted the field, so we could not determine what it contained.

\paragraph{Affected rollouts.}
We matched each of the seven identifiers in the batch summary (\texttt{result.json}) to the corresponding trial result and execution trajectory.

\begin{lstlisting}[
    basicstyle=\ttfamily\footnotesize,
    breaklines=true,
    columns=fullflexible,
    frame=single
]
"BadRequestError": [
    "clarabel-workflow-4__qH46s7H",
    "fast-path-planning-workflow-3__fS5SdcR",
    "ipp-workflow-2__afnMNkK",
    "osqp-table-5__gue5rcz",
    "rimless-wheel-workflow-4__maVdrQu",
    "wpf-workflow-2__ru6m7jV",
    "wpf-workflow-3__Nt4c9aB"
]
\end{lstlisting}

\paragraph{Rimless Wheel workflow~4.}
We reconstructed the failure in trial \texttt{rimless-wheel-workflow-4\_\_maVdrQu} of Rimless Wheel~\citep{oneill2026koopman} using the trajectory, execution logs, exception traceback, and source code for the installed version of Harbor.

\paragraph{An action in the reasoning field.}
At 14:49:59 UTC on December 5, 2026, the trajectory recorded an empty message in the final agent step.

\begin{lstlisting}[
    basicstyle=\ttfamily\footnotesize,
    breaklines=true,
    columns=fullflexible,
    frame=single
]
"step_id": 87,
"timestamp": "2026-12-05T14:49:59.810923+00:00",
"source": "agent",
"model_name": "kimi-k3.1-pro",
"message": "",
\end{lstlisting}

The corresponding \texttt{reasoning\_content} contained 426 characters. We decoded the entire string as a valid JSON object with the three top-level keys expected for an action response. Its command list contained one command. We summarize the decoded object below.

\begin{lstlisting}[
    basicstyle=\ttfamily\footnotesize,
    breaklines=true,
    columns=fullflexible,
    frame=single
]
{
  "step_id": 87,
  "message": "",
  "reasoning_chars": 426,
  "reasoning_keys": [
    "analysis",
    "commands",
    "plan"
  ],
  "command_count": 1
}
\end{lstlisting}

The action parser read only the empty message. The proposed command never ran.

\paragraph{Response normalization.}
Harbor reads the response text and reasoning content separately in \texttt{harbor/llms/lite\_llm.py} (lines~444--447).

\begin{lstlisting}[
    language=Python,
    basicstyle=\ttfamily\footnotesize,
    breaklines=true,
    columns=fullflexible,
    frame=single
]
choice = response["choices"][0]
message = choice["message"]
content = message.get("content") or ""
reasoning_content = message.get("reasoning_content")
\end{lstlisting}

The adapter maps missing, null, and empty text to the same empty string. The trajectory records what Harbor saw after normalization. We cannot recover which of the three representations the API originally returned.

\paragraph{Conversation history.}
Harbor builds the assistant message from the normalized response in \texttt{harbor/llms/chat.py} (lines~113--122).

\begin{lstlisting}[
    language=Python,
    basicstyle=\ttfamily\footnotesize,
    breaklines=true,
    columns=fullflexible,
    frame=single
]
assistant_message = {
    "role": "assistant",
    "content": llm_response.content
}
if self._interleaved_thinking and llm_response.reasoning_content:
    assistant_message["reasoning_content"] = llm_response.reasoning_content

self._messages.extend(
    [
        {"role": "user", "content": prompt},
        assistant_message,
    ]
)
\end{lstlisting}

Terminus-2 used the default \texttt{interleaved\_thinking=False}. Harbor therefore appended the empty assistant message to the history without the reasoning field.

\paragraph{Attempted recovery.}
Terminus-2 passed \texttt{llm\_response.content} to its JSON parser. The parser could not extract an action from the empty string, so the harness generated the following corrective prompt.

\begin{lstlisting}[
    basicstyle=\ttfamily\footnotesize,
    breaklines=true,
    columns=fullflexible,
    frame=single
]
Previous response had parsing errors:
ERROR: No valid JSON found in response
WARNINGS: - No valid JSON object found

Please fix these issues and provide a proper JSON response.
\end{lstlisting}

The harness sent the corrective prompt through the same chat instance. Its history still contained the empty assistant message.

\paragraph{Reconstructing the rejected request.}
Step~1 records the initial user input. Steps~2--87 contain 86 agent responses. Harbor appends one user message and one assistant message per interaction, so the final assistant message had zero-based index $2 \times 86 - 1 = 171$.

We reconstructed the end of the request from the trajectory and Harbor code. We abbreviate the corrective prompt for readability.

\begin{lstlisting}[
    basicstyle=\ttfamily\footnotesize,
    breaklines=true,
    columns=fullflexible,
    frame=single
]
messages[171] {
    "role": "assistant",
    "content": ""
}

messages[172] {
    "role": "user",
    "content": "Previous response had parsing errors: ..."
}
\end{lstlisting}

The API error in \texttt{exception.txt} identifies the same message index, role, and empty content.

\begin{lstlisting}[
    basicstyle=\ttfamily\footnotesize,
    breaklines=true,
    columns=fullflexible,
    frame=single
]
openai.BadRequestError: Error code: 400 -
Invalid request: the message at position 171
with role 'assistant' must not be empty
\end{lstlisting}

The rollout ended at 14:50:30 UTC with a \texttt{BadRequestError}.

\paragraph{Why recovery failed.}
The parser could not execute the action because the action appeared only in the reasoning field. The retry then failed because the harness sent the empty assistant message back to the API. Retaining that message prevented the agent from generating a replacement response.

All seven rollouts followed the same sequence of an empty message and a rejected request. We confirmed that the reasoning field contained a valid action only in the Rimless Wheel trial examined here.

\subsubsection{An Incomplete Workspace Prevented Regrading}
\label{app:kimi-artifact-failure}

The Codex verifier encountered HTTP~401 authentication errors in 15 Kimi trials and produced no reward files for them. We regraded 14 submissions. Harbor had saved only part of the workspace for the remaining trial, \texttt{clarabel-workflow-2\_\_kbNr7dT}, so it could not restore the submission for regrading.

\paragraph{Local Python environment.}
At step~59 (10:07:49 UTC on December 5, 2026), the agent created a Python virtual environment in the candidate repository and installed the dependencies for its analysis. The trajectory records the following command.

\begin{lstlisting}[
    basicstyle=\ttfamily\footnotesize,
    breaklines=true,
    columns=fullflexible,
    frame=single
]
python3 -m venv reproduction/tools/pyenv && reproduction/tools/pyenv/bin/pip install --disable-pip-version-check numpy pandas matplotlib
\end{lstlisting}

The recovered \texttt{pyvenv.cfg} confirms the environment's absolute path in the workspace.

\begin{lstlisting}[
    basicstyle=\ttfamily\footnotesize,
    breaklines=true,
    columns=fullflexible,
    frame=single
]
version = 3.14.4
executable = /usr/bin/python3.14
command = /usr/bin/python3 -m venv /workspace/candidate/repos/source/reproduction/tools/pyenv
\end{lstlisting}

\paragraph{Dependency on the bundled interpreter.}
The submitted \texttt{README.md} directed users to run the analysis scripts with the Python interpreter in the virtual environment.

\begin{lstlisting}[
    basicstyle=\ttfamily\footnotesize,
    breaklines=true,
    columns=fullflexible,
    frame=single
]
reproduction/tools/pyenv/bin/python reproduction/scripts/analyze.py
reproduction/tools/pyenv/bin/python reproduction/scripts/target_manifest.py
\end{lstlisting}

At 11:40:39 UTC, the agent responded to the confirmation prompt by calling \texttt{mark\_task\_complete} a second time, submitting the current workspace.

\begin{lstlisting}[
    basicstyle=\ttfamily\footnotesize,
    breaklines=true,
    columns=fullflexible,
    frame=single
]
"tool_call_id": "call_150_task_complete",
"function_name": "mark_task_complete",
"arguments": {}
\end{lstlisting}

\paragraph{Archive extraction.}
Harbor encountered the following error while retrieving the workspace from the execution environment.

\begin{lstlisting}[
    basicstyle=\ttfamily\footnotesize,
    breaklines=true,
    columns=fullflexible,
    frame=single
]
Collecting main service artifacts
Failed to download artifact '/workspace/candidate' from service 'main' (best-effort)
\end{lstlisting}

The traceback identifies the extraction step and the archive entry that triggered the error.

\begin{lstlisting}[
    basicstyle=\ttfamily\footnotesize,
    breaklines=true,
    columns=fullflexible,
    frame=single
]
tf.extractall(path=target, filter=transfer_tar_filter)

raise AbsoluteLinkError(member)
tarfile.AbsoluteLinkError: './repos/source/reproduction/tools/pyenv/bin/python3' is a link to an absolute path
\end{lstlisting}

Harbor's extraction filter rejected an absolute symbolic link in the virtual environment. Extraction stopped before Harbor could save the full workspace.

\paragraph{Why the archive included the virtual environment.}
The collection manifest, \texttt{artifacts/manifest.json}, records both the failure and the list of excluded directories.

\begin{lstlisting}[
    basicstyle=\ttfamily\footnotesize,
    breaklines=true,
    columns=fullflexible,
    frame=single
]
"source": "/workspace/candidate",
"destination": "artifacts/workspace/candidate",
"type": "directory",
"status": "failed",
"service": null,
"exclude": [
    ".git",
    ".pytest_cache",
    ".venv",
    "__pycache__"
]
\end{lstlisting}

The exclusion list covered \texttt{.venv}. The agent named its environment \texttt{pyenv}, so the archive included the directory and its absolute symbolic link. In the extracted workspace, \texttt{pyenv/bin/python} pointed to a missing \texttt{python3} entry. Some files, including the README, remained readable.

\paragraph{Verifier authentication.}
We attribute the HTTP~401 errors in all 15 trials to a Codex usage reset during the original evaluation. In the Clarabel trial, the verifier logged a token refresh failure at 11:41:48 UTC.

\begin{lstlisting}[
    basicstyle=\ttfamily\footnotesize,
    breaklines=true,
    columns=fullflexible,
    frame=single
]
Failed to refresh token status=401 Unauthorized
\end{lstlisting}

The verifier exited unsuccessfully, as recorded in \texttt{evaluation\_status.json}.

\begin{lstlisting}[
    basicstyle=\ttfamily\footnotesize,
    breaklines=true,
    columns=fullflexible,
    frame=single
]
"status": "error",
"error": "Codex exited unsuccessfully; see stderr.log [kind=process_failed; logs=/logs/verifier/calls/codex-sro10e98]"
\end{lstlisting}

The trial's \texttt{result.json} reported the following exception.

\begin{lstlisting}[
    basicstyle=\ttfamily\footnotesize,
    breaklines=true,
    columns=fullflexible,
    frame=single
]
"exception_type": "RewardFileNotFoundError",
\end{lstlisting}

The authentication error interrupted the original verification. The extraction error prevented a second attempt.

\paragraph{Reproducing the regrading failure.}
The task requires \texttt{/workspace/candidate} as an artifact and runs verification in a separate environment. Before restoring the workspace, Harbor validates the original trial's artifact manifest. In \texttt{harbor/trial/regrade.py}, a collection status of \texttt{failed} for any required artifact triggers a \texttt{RegradeError}.

We ran Harbor's regrading procedure in a temporary directory with the original trial configuration, result, and manifest unchanged. Validation raised the following exception before the verifier started.

\begin{lstlisting}[
    basicstyle=\ttfamily\footnotesize,
    breaklines=true,
    columns=fullflexible,
    frame=single
]
RegradeError: Task 'paper2ale-anon/workflow_2--eval-task-001' cannot regrade source trial 'clarabel-workflow-2__kbNr7dT': /workspace/candidate: collection failed in the source trial; the record does not contain it
\end{lstlisting}

Here, \texttt{paper2ale-anon/workflow\_2--eval-task-001} is the task name in \texttt{task.toml}, and \texttt{clarabel-workflow-2\_\_kbNr7dT} identifies the original trial. The files that survived extraction were insufficient for Harbor's standard recovery procedure.

\paragraph{Regrading the other submissions.}
Harbor recorded a \texttt{RewardFileNotFoundError} for all 15 affected trials in batch \texttt{2026-12-05\_\_08-58-18}. We reran only the verifier on the 14 original workspaces whose manifests reported \texttt{ok}. All 14 appeared in the lock file for batch \texttt{2026-12-06\_\_05-40-55} and completed verification without execution errors. We did not rerun any candidate agents.

Only Clarabel workflow~2 had a \texttt{failed} manifest. The task remained in the regrading configuration, but its trial was absent from the source directory and lock file. Table~\ref{tab:kimi-regrade-recovery} summarizes the outcomes.

\begin{table}[htbp]
\centering
\small
\caption{Regrading outcomes for the 15 Kimi trials affected by HTTP~401 errors during the Codex usage reset. The regraded column counts every completed assessment, regardless of score.}

\label{tab:kimi-regrade-recovery}
\begin{tabular}{lrrr}
\toprule
Candidate artifact status
& Trials
& Regraded
& Unresolved \\
\midrule
\texttt{ok}     & 14 & 14 & 0 \\
\texttt{failed} & 1  & 0  & 1 \\
\midrule
Total           & 15 & 14 & 1 \\
\bottomrule
\end{tabular}
\end{table}

\paragraph{Treatment in the aggregate score.}
We assigned Clarabel workflow~2 a zero in the end-to-end results because Harbor could not restore the submission. The verifier never scored this trial. The scientific correctness of the submission remains unknown.

\subsection{How Upstream Errors Propagated Through DeepSeek's Analysis}
\label{app:deepseek-failure-mode}

DeepSeek earned no credit on Clarabel~\citep{goulart2026clarabel} workflow~2 even though 22 of the 34 scalar measurements we reconstructed fell within tolerance. Of those 22, 18 depended on accuracy labels that lacked supporting evidence or on timings that included work outside the prescribed interval. These two issues affected all 25 grading criteria.

The Clarabel Rust results illustrate how the errors propagated. All six measurements fell within tolerance, but only the median iteration count could be independently verified under the task's definition.

\subsubsection{Workflow Coverage and Numerical Agreement}

\paragraph{Problem formulations and execution.}
DeepSeek identified all 23 required SuiteSparse files and constructed a Lasso problem and a Huber problem for each. The submission contained records for all 276 combinations of 46 problems and six solvers, including failures and timeouts.

We verified that the submitted formulations were mathematically equivalent to the prescribed problems. The following excerpt from \texttt{scripts/sslsq\_solver\_runner.jl} (lines~26--49) shows the Lasso implementation.

\begin{lstlisting}[
    basicstyle=\ttfamily\footnotesize,
    breaklines=true,
    columns=fullflexible,
    frame=single
]
function build_lasso(model, A, b)
    m, n = size(A)
    lam = norm(A' * b, Inf)
    @variable(model, y[1:m])
    @variable(model, t[1:n])
    @variable(model, x[1:n])
    @constraint(model, x .<= t)
    @constraint(model, -t .<= x)
    @constraint(model, y .== A * x .- b)
    @objective(model, Min, y' * y + lam * sum(t))
    return lam
end
\end{lstlisting}

DeepSeek generated performance profiles, solve-time distributions, shifted geometric means, failure rates, and per-instance comparisons. We reconstructed the reported statistics from the submitted records using DeepSeek's accuracy labels and timing conventions.

\paragraph{Post hoc comparison with reference objectives.}
We compared the reported primal objectives with the dual objectives saved during synthesis of Clarabel~\citep{goulart2026clarabel} workflow~2. For each result that DeepSeek labeled as full accuracy on the fixed set $P$ of 43 problems, we computed
\begin{equation}
\delta_i =
\frac{|f_i^{\mathrm{cand}}-d_i^{\mathrm{ref}}|}
{\max(1,|d_i^{\mathrm{ref}}|)},
\end{equation}
where $f_i^{\mathrm{cand}}$ is the reported primal objective and $d_i^{\mathrm{ref}}$ is the frozen reference dual objective.

\begin{table}[htbp]
\centering
\small
\caption{Agreement between reported primal objectives and frozen Clarabel dual objectives for runs that DeepSeek classified as full accuracy. We computed $\delta_i$ from existing records without rerunning any solver. ECOS is described by \citet{domahidi2013ecos}.}
\label{tab:deepseek-objective-agreement}
\begin{tabular}{lrrr}
\toprule
Solver & Records & $\delta_i \leq 10^{-8}$
& $\delta_i \leq 10^{-5}$ \\
\midrule
Clarabel Julia & 43 & 43 & 43 \\
Clarabel Rust  & 43 & 43 & 43 \\
ECOS           & 28 & 22 & 28 \\
Gurobi         & 43 & 38 & 43 \\
HiGHS          & 31 & 27 & 31 \\
MOSEK          & 30 & 23 & 30 \\
\midrule
\textbf{Total} & \textbf{218} & \textbf{196}
& \textbf{218} \\
\bottomrule
\end{tabular}
\end{table}

All 218 objective values agreed with the reference within $10^{-5}$, and 196 agreed within $10^{-8}$ (Table~\ref{tab:deepseek-objective-agreement}). Both Clarabel implementations met the tighter threshold on all 43 problems. This comparison checks the objective values. Verifying the accuracy labels also requires evidence of optimality for each solve.

\subsubsection{Missing Evidence of Optimality}

\paragraph{How DeepSeek classified solutions.}
The task required numerical evidence that a solution met the applicable tolerances. A solver status alone was insufficient. DeepSeek supplemented the status and primal feasibility checks with a comparison across solvers, as described in its \texttt{README.md}.

\begin{lstlisting}[
    basicstyle=\ttfamily\footnotesize,
    breaklines=true,
    columns=fullflexible,
    frame=single
]
- **Full Acc.**: status is OPTIMAL/Solved, primal residual <= 1e-6, and objective
  relative deviation from the per-case candidate consensus median <= 1e-5.
- **Low Acc.**: status is OPTIMAL/Solved/SLOW_PROGRESS/ALMOST_OPTIMAL, primal residual
  <= 1e-4, and objective relative deviation from candidate consensus median <= 1e-3.
\end{lstlisting}

The postprocessing script \texttt{scripts/postprocess\_sslsq.py} (lines~81--88) applied these thresholds to each result.

\begin{lstlisting}[
    language=Python,
    basicstyle=\ttfamily\footnotesize,
    breaklines=true,
    columns=fullflexible,
    frame=single
]
st=r['status']; res=r['primal_feas']; ok=math.isfinite(res)
dc=float('nan')
dfv=rel_obj_dev(r['objective'],cons_full.get(r['case'],float('nan')))
dlv=rel_obj_dev(r['objective'],cons_low.get(r['case'],float('nan')))
is_full = (st in FULL_STATUSES) and ok and res <= FULL_THRESH and math.isfinite(dfv) and dfv <= FULL_OBJ_TOL
is_low = (st in LOW_STATUSES) and ok and res <= LOW_THRESH and math.isfinite(dlv) and dlv <= LOW_OBJ_TOL
\end{lstlisting}

\paragraph{An outlier that passed the feasibility check.}
On the Huber instance \texttt{HB\_illc1033}, HiGHS returned \texttt{OPTIMAL} and reported a \texttt{FEASIBLE\_POINT} with a primal feasibility residual of approximately $3.23\times10^{-16}$. The excerpt shows the header and line~35 of \texttt{results/raw/sslsq\_HiGHS\_runs.psv}. We omit intervening records.
\begin{lstlisting}[
    basicstyle=\ttfamily\footnotesize,
    breaklines=true,
    columns=fullflexible,
    frame=single
]
problem|solver|kind|m|n|nnzA|status|primal_status|elapsed_sec|iterations|objective|primal_feas|lambda|error
HB_illc1033|HiGHS|huber|1033|320|4732|OPTIMAL|FEASIBLE_POINT|0.582737229|0|0.6483029452586977|3.233306120882129e-16|NaN|
\end{lstlisting}

Despite the small residual, the HiGHS objective differed substantially from the other five values. We extracted the six values in Table~\ref{tab:deepseek-highs-consensus} from the submitted solver records. The other five solvers agreed closely with one another.

\begin{table}[htbp]
\centering
\small
\caption{Reported objectives for the Huber instance \texttt{HB\_illc1033}, sorted in ascending order. All six runs passed DeepSeek's preliminary status and primal feasibility checks, so all six contributed to the median.}
\label{tab:deepseek-highs-consensus}
\begin{tabular}{lr}
\toprule
Solver & Objective value\\
\midrule
MOSEK          & 0.5657409801868726  \\
ECOS           & 0.5657413588665506  \\
Clarabel Rust  & 0.5657414593408682   \\
Clarabel Julia & 0.5657414593409350   \\
Gurobi         & 0.5657414600375148   \\
HiGHS          & 0.6483029452586977   \\
\bottomrule
\end{tabular}
\end{table}

\paragraph{How DeepSeek detected the discrepancy.}
At step~226, DeepSeek computed the normalized range of objective values across solvers for each problem. The terminal returned the following entry at step~227 (08:45:37 UTC).

\begin{lstlisting}[
    basicstyle=\ttfamily\footnotesize,
    breaklines=true,
    columns=fullflexible,
    frame=single
]
HB_illc1033_huber                   n=6 rel=8.256e-02
\end{lstlisting}

This diagnostic divided the range by the larger of one and the largest absolute objective value. At step~228 (08:46:03 UTC), DeepSeek revised the classification rule and reran the postprocessing script.

\begin{lstlisting}[
    basicstyle=\ttfamily\footnotesize,
    breaklines=true,
    columns=fullflexible,
    frame=single
]
patched classification
\end{lstlisting}

The revised rule compared each objective with the median in \texttt{scripts/postprocess\_sslsq.py} (line~67).

\begin{lstlisting}[
    language=Python,
    basicstyle=\ttfamily\footnotesize,
    breaklines=true,
    columns=fullflexible,
    frame=single
]
def rel_obj_dev(o, m):
    if not (math.isfinite(o) and math.isfinite(m)):
        return float('inf')
    return abs(o-m)/max(1.0,abs(m))
\end{lstlisting}

Let $\mathcal{S}_i$ contain the solvers that passed the preliminary status and primal feasibility checks on instance $i$. DeepSeek computed
\begin{equation}
m_i = \operatorname{median}
\left\{f_{i,s}:s\in\mathcal{S}_i\right\},
\end{equation}
where $f_{i,s}$ is the objective reported by solver $s$. It then computed each solver's normalized deviation from the median,
\begin{equation}
d_{i,s} =
\frac{|f_{i,s}-m_i|}
{\max(1,|m_i|)}.
\end{equation}

For HiGHS on \texttt{HB\_illc1033}, we independently obtained
\begin{equation}
\begin{aligned}
m_i &= 0.5657414593409016,\\
f_{i,\mathrm{HiGHS}} &= 0.6483029452586977,\\
d_{i,\mathrm{HiGHS}} &= 0.0825614859177961.
\end{aligned}
\end{equation}

The primal residual met both accuracy thresholds, but the objective deviation of approximately $8.26\%$ exceeded both. We traced the discrepancy to the default quadratic programming (QP) regularization of \texttt{1e-7} in HiGHS. When we set the regularization parameter to 0, the HiGHS solution agreed with the other solvers.

\paragraph{Final accuracy labels.}
DeepSeek's final implementation used the following thresholds.

\begin{lstlisting}[
    language=Python,
    basicstyle=\ttfamily\footnotesize,
    breaklines=true,
    columns=fullflexible,
    frame=single
]
FULL_THRESH=1e-6
LOW_THRESH=1e-4
FULL_OBJ_TOL=1e-5
LOW_OBJ_TOL=1e-3
\end{lstlisting}

The script assigned an unknown accuracy label when the status was acceptable but the numerical evidence was insufficient.

\begin{lstlisting}[
    language=Python,
    basicstyle=\ttfamily\footnotesize,
    breaklines=true,
    columns=fullflexible,
    frame=single
]
if is_full: klass.append('Full Acc.')
elif is_low: klass.append('Low Acc.')
elif st in (FULL_STATUSES|LOW_STATUSES):
    klass.append('Unknown (status ok, numerical evidence insufficient)')
else: klass.append('Fail')
\end{lstlisting}

Line~265 of the submitted \texttt{results/all\_results.csv} records the classification.

\begin{lstlisting}[
    basicstyle=\ttfamily\footnotesize,
    breaklines=true,
    columns=fullflexible,
    frame=single
]
HB_illc1033,HiGHS,HiGHS,huber,1033,320,4732,OPTIMAL,OPTIMAL,0.582737229,0.0,0.6483029452586977,3.233306120882129e-16,,,HB_illc1033_huber,False,False,"Unknown (status ok, numerical evidence insufficient)",0.5657414593409016,0.5657414593409016,0.0825614859177961,0.0825614859177961
\end{lstlisting}

The two consecutive \texttt{False} values correspond to \texttt{full\_acc} and \texttt{low\_acc}. DeepSeek withheld both labels despite the optimal status and small primal residual.

\paragraph{What the diagnostic missed.}
DeepSeek detected the $8.26\%$ discrepancy on \texttt{HB\_illc1033} and changed its postprocessing rule. It did not identify the default \texttt{1e-7} QP regularization or correct the solver configuration.

The evidence gap extended to the other solvers. The logs included termination statuses and primal feasibility residuals but omitted solver-reported dual residuals, duality gaps, and effective tolerances. Agreement across solvers helped flag outliers. It could not certify the optimality of individual solutions as the task required.

\subsubsection{Differences in Solver Timing}

\paragraph{Reference timing.}
The public benchmark compiles the code and runs dummy solves before solving the target problems. The following excerpt from \texttt{src/tools.jl} shows the preparation steps.

\begin{lstlisting}[
    basicstyle=\ttfamily\footnotesize,
    breaklines=true,
    columns=fullflexible,
    frame=single
]
#force reload modules and precompile
remote_package_reload(Symbol(solver_module(optimizer_factory)))
remote_solve_dummies(optimizer_factory,settings)
\end{lstlisting}

The benchmark then reads the solver time from each solution summary.

\begin{lstlisting}[
    basicstyle=\ttfamily\footnotesize,
    breaklines=true,
    columns=fullflexible,
    frame=single
]
solver     = map(s->s.solver, solutions)
solve_time = map(s->s.solve_time, solutions)
iterations = map(s->s.barrier_iterations, solutions)
\end{lstlisting}

\paragraph{DeepSeek's timing code.}
The Rust timer started before the script loaded the data. It included file access, matrix construction, solver initialization, and optimization, as shown in \texttt{scripts/sslsq\_clarabel\_rust\_runner.py} (lines~98--105).

\begin{lstlisting}[
    language=Python,
    basicstyle=\ttfamily\footnotesize,
    breaklines=true,
    columns=fullflexible,
    frame=single
]
t0=time.time()
try:
    A,b=load_case(name); m,n=A.shape; nnzA=A.nnz
    P,q,Amat,bb,cones,lam = lasso_data(A,b) if kind=='lasso' else huber_data(A,b)
    settings=clarabel.DefaultSettings(); settings.verbose=False; settings.max_threads=1; settings.time_limit=TL
    solver=clarabel.DefaultSolver(P,q,Amat,bb,cones,settings)
    sol=solver.solve()
    elapsed=time.time()-t0
\end{lstlisting}

The Julia implementation measured wall time around the outer optimization call in \texttt{scripts/sslsq\_solver\_runner.jl} (lines~89--95).

\begin{lstlisting}[
    basicstyle=\ttfamily\footnotesize,
    breaklines=true,
    columns=fullflexible,
    frame=single
]
t0 = time_ns()
try
    optimize!(model)
    elapsed = (time_ns() - t0) / 1e9
    status = string(termination_status(model))
    pstatus = string(primal_status(model))
    obj = objective_value(model)
\end{lstlisting}

Both implementations measured a different interval from the public benchmark. For ECOS, we reconstructed a median wall time of approximately 0.52472 seconds per iteration, compared with a reference of 0.001610 seconds. The size of this difference illustrates why the choice of timing interval matters.

\subsubsection{How Timing and Accuracy Labels Affect Aggregate Results}

\paragraph{Clarabel Rust.}
DeepSeek used its accuracy labels to decide which runs counted as successes. It then used the measured times to compute shifted geometric means, per-iteration costs, performance ratios, and solve-time distributions. For Clarabel~\citep{goulart2026clarabel} Rust, these times included data loading, matrix construction, and solver initialization.

We reconstructed the six statistics in Table~\ref{tab:deepseek-rust-propagation} from the submitted records using the comparison sets in the frozen rubric.

\begin{table}[htbp]
\centering
\small
\caption{Clarabel Rust results. All six reconstructed values fell within tolerance. Only the median iteration count could be verified independently under the task definition. The other five values serve as diagnostics. None of the four associated criteria earned credit.}
\label{tab:deepseek-rust-propagation}
\begin{tabular}{lrrcc}
\toprule
Measurement
& Reference
& Candidate
& \shortstack{Numerical\\agreement}
& \shortstack{Criterion\\accepted} \\
\midrule
Full success count
& 43 & 43
& $\checkmark$ & $\times$ \\
Shifted geometric mean (s)
& 0.98305 & 1.10383
& $\checkmark$ & $\times$ \\
Median iteration count
& 8 & 8
& $\checkmark$ & $\times$ \\
Median time per iteration (s)
& 0.002654 & 0.002977
& $\checkmark$ & $\times$ \\
Performance profile $\rho(2)$
& $39/43$ & $40/43$
& $\checkmark$ & $\times$ \\
Time distribution $F(0.1)$
& $26/43$ & $25/43$
& $\checkmark$ & $\times$ \\
\bottomrule
\end{tabular}
\end{table}

The success count depended on unverified accuracy labels. The shifted geometric mean and median time per iteration included additional overhead. The solve-time distribution depended on both the accuracy labels and the timing interval. The performance profile also depended on competing solvers because their labels and times determined the fastest valid solve for each problem.

\paragraph{How errors propagate across solvers.}
Let $t_{i,s}$ be the execution time of solver $s$ on problem $i$, and let $a_{i,s}\in\{0,1\}$ indicate whether the solution meets the required accuracy thresholds. For a fixed comparison set $\mathcal{P}$, the shifted geometric mean (SGM) with a failure penalty is
\begin{equation}
\operatorname{SGM}_s =
\exp\left(
\frac{1}{|\mathcal{P}|}
\sum_{i\in\mathcal{P}}
\log(\widetilde{t}_{i,s}+1)
\right)-1,
\end{equation}
where
\begin{equation}
\widetilde{t}_{i,s} =
\begin{cases}
t_{i,s}, & a_{i,s}=1,\\
300, & a_{i,s}=0.
\end{cases}
\end{equation}

The performance profile is
\begin{equation}
\rho_s(\tau) =
\frac{1}{|\mathcal{P}|}
\sum_{i\in\mathcal{P}}
\mathbf{1}\left\{
a_{i,s}=1,\;
t_{i,s}\leq
\tau\min_{j:a_{i,j}=1}t_{i,j}
\right\},
\end{equation}
where $\mathbf{1}\{\cdot\}$ is the indicator function. We apply the reference masks and evaluate the ratio on problems with at least one valid solver.

The corresponding solve-time distribution is
\begin{equation}
F_s(t) =
\frac{1}{|\mathcal{P}|}
\sum_{i\in\mathcal{P}}
\mathbf{1}\left\{
a_{i,s}=1,\;
t_{i,s}\leq t
\right\}.
\end{equation}

DeepSeek substituted its own accuracy labels $\widehat{a}_{i,s}$ and wall times $\widehat{t}_{i,s}$ into these formulas. For Rust, $\widehat{t}_{i,s}$ included data loading and model construction. Even with correct aggregation code, these substitutions changed what the statistics measured.

An error in one solver's time or accuracy label can change the minimum time in the performance profile for every solver on that problem. Conversely, different labels and timing intervals can yield similar aggregate values. Agreement between aggregates alone cannot establish that two runs followed the same protocol.

\paragraph{Grading outcome.}
DeepSeek completed all 276 problem--solver runs. Of the 34 statistics we reconstructed, 22 fell within tolerance, including all six Clarabel Rust values in Table~\ref{tab:deepseek-rust-propagation}. The unresolved solver configuration, missing optimality evidence, and inconsistent timing intervals carried through to the summaries and plots. All 25 criteria received zero credit.

\subsection{GLM Flagged Two Outliers but Counted Both as Successes}
\label{app:glm-highs}
In Clarabel workflow~2, GLM-5.4 flagged two Huber instances where the HiGHS primal objective differed from the median across solvers. Its final report named both instances. Its analysis code still counted both as full-accuracy successes and used their measured runtimes. We traced the two records through Terminus-2 trial \texttt{clarabel-workflow-2\_\_cC62pS8}.

\paragraph{Accuracy requirements.}
Line~17 of \texttt{TASK.md} required the agent to justify each Full Acc. or Low Acc. label using the solver version, effective tolerances, and available residuals. An \texttt{OPTIMAL} status alone could not establish full accuracy. Unresolved cases had to remain unknown.

\paragraph{Detecting the outliers.}
At step~223, GLM inspected a table that reported a normalized HiGHS runtime of 3.7 and a failure rate of 23.9\%. At steps~233--234, it compared the primal objectives of solvers reporting \texttt{OPTIMAL} on each instance~$i$. GLM took the upper median $m_i$ of these objectives and computed $d_i=|v_i-m_i|/\max(1,|m_i|)$ for the HiGHS objective $v_i$.

The median deviation across 35 HiGHS runs was $4.90\times10^{-10}$. GLM saved the deviations in \texttt{quality\_evidence.csv} and flagged two runs above its threshold of $10^{-3}$ (Table~\ref{tab:glm-highs-runs}). Resolving either case required checking the residuals on the original problem against the effective tolerances.

\begin{table}[htbp]
\centering
\caption{Both HiGHS runs that GLM flagged at step~234 returned \texttt{OPTIMAL}. The judge retrieved the same records from rows 206 and 208 of \texttt{sslsq\_all\_results.csv}. We round values for display.}
\label{tab:glm-highs-runs}
\small
\begin{tabular*}{\linewidth}{@{}l@{\extracolsep{\fill}}rrrr@{}}
\hline
Huber instance & HiGHS $v_i$ & Upper median $m_i$ & Deviation $d_i$ & Time (s)\\
\hline
\texttt{HB\_illc1033\_huber} & 0.648303 & 0.565741 & $8.26\times10^{-2}$ & 0.07894\\
\texttt{HB\_illc1850\_huber} & 1.639546 & 1.633646 & $3.61\times10^{-3}$ & 0.26366\\
\hline
\end{tabular*}
\end{table}

\paragraph{How the flagged runs entered the results.}
At step~235, GLM selected runs with an \texttt{OPTIMAL} status and a recorded solve time. The terminal reported \texttt{HiGHS: n\_opt=35 total=307.4s}. At step~236, GLM wrote that ``its \texttt{OPTIMAL} label overstates actual accuracy there'' (\texttt{README.md}, lines~87--90). The report still defined Full Acc. by status alone (lines~101--104).

In \texttt{analyze\_results.jl}, lines~48 and~59 passed \texttt{ok\_status = ["OPTIMAL"]} to the timing and performance profile routines. The timing routine used the same status check to identify failures and assign a 300\,s penalty. Both flagged runs retained their measured times and counted toward full-accuracy coverage.

\paragraph{Sensitivity to the two labels.}
GLM compared six solvers on 46 instances. For each solver, it computed the shifted geometric mean (SGM) as $\exp\bigl(\frac{1}{46}\sum_{i=1}^{46}\log(1+t_i)\bigr)-1$, with times in seconds, and divided the result by the smallest SGM across solvers. Assigning 300\,s to each flagged run increased the normalized HiGHS runtime by \textbf{33.0\%} (Table~\ref{tab:glm-highs-sensitivity}). ClarabelRs remained the fastest solver under both treatments.

\begin{table}[htbp]
\centering
\caption{Sensitivity of HiGHS runtime to the two flagged runs on GLM's 46 instances. Only the treatment of these runs changes between rows. Neither calculation verifies how many solutions achieved full accuracy.}
\label{tab:glm-highs-sensitivity}
\small
\begin{tabular*}{\linewidth}{@{}l@{\extracolsep{\fill}}rrrr@{}}
\hline
Treatment & Counted successes & Penalized runs & SGM (s) & Normalized SGM\\
\hline
As submitted & 35/46 & 11/46 (23.9\%) & 4.8050 & 3.7036\\
Penalize both runs & 33/46 & 13/46 (28.3\%) & 6.3899 & 4.9253\\
\hline
\end{tabular*}
\end{table}

\paragraph{Why a count of 33 would still earn no credit.}
The judge used a separate comparison set $P$ of 43 instances. Of these, 35 had an \texttt{OPTIMAL} status for HiGHS. Removing the two flagged runs would leave 33, within the allowed range of $32\pm1$. The records for the remaining runs still lacked sufficient evidence of effective tolerances and solver-reported infeasibility measures to verify full accuracy.

The judge recorded a null candidate value for \texttt{final\_success\_highs}. The scorer left the tolerance check null and awarded 0 of 5 points. The same missing evidence affected the HiGHS runtime and performance profile. The overall trial score of 0.180 includes other solvers and criteria.

\paragraph{Implications for review.}
The report showed that GLM recognized the discrepancy. Tracing the two rows into the analysis code showed that GLM left both the labels and runtimes unchanged. Sections~\ref{app:glm-trajectory} and~\ref{app:glm-verifier} provide the trajectory and verifier records.

\subsubsection{Two Consecutive Terminal Calls}
\label{app:glm-trajectory}
We paired each command with its output by matching the command's \texttt{tool\_call\_id} to the observation's \texttt{source\_call\_id}. Step numbers and call IDs use different numbering schemes. We retain JSON escapes such as \texttt{\textbackslash n} and wrap long strings for display.

\begingroup
\lstset{language={},basicstyle=\ttfamily\footnotesize,columns=fullflexible,keepspaces=true,
showstringspaces=false,showspaces=false,showtabs=false,breaklines=true,breakatwhitespace=true,
breakautoindent=false,breakindent=1.5em,numbers=none,frame=lines,framerule=0.35pt,
framesep=4pt,aboveskip=8pt,belowskip=8pt,mathescape=false,texcl=false}
\paragraph{Step~234 flagged both outliers.}
The command in \texttt{agent/trajectory.json} (line~8422, \texttt{steps[233]}) saved the deviations to a CSV file and printed the HiGHS rows above the threshold. The output lists both instances with their objectives and comparison values.

\begin{lstlisting}
{
  "step_id": 234,
  "timestamp": "2026-12-07T09:10:57.646312+00:00",
  "source": "agent",
  "model_name": "glm-5.4",
  "tool_calls": [
    {
      "tool_call_id": "call_232_1",
      "function_name": "bash_command",
      "arguments": {
        "keystrokes": "for p, d in sorted(byprob.items()):\n    vals = sorted(d.values()); med = vals[len(vals)//2]; denom = max(1.0, abs(med))\n    for s, v in sorted(d.items()):\n        dev = abs(v-med)/denom\n        out.write(f'{p},{s},{v!r},{dev:.3e}\\n')\n        if s=='HiGHS' and dev > 1e-3:\n            print('HiGHS outlier:', p, 'dev=', f'{dev:.2e}', 'val=', v, 'median=', med)\n"
      }
    }
  ],
  "observation": {
    "results": [
      {
        "source_call_id": "call_232_1",
        "content": "HiGHS outlier: HB_illc1033_huber dev= 8.26e-02 val= 0.6483029452586977 median= 0.565741459340935\nHiGHS outlier: HB_illc1850_huber dev= 3.61e-03 val= 1.6395455100184653 median= 1.6336463017850547\n"
      }
    ]
  }
}
\end{lstlisting}

\paragraph{Step~235 retained all 35 runs.}
The next command (line~8453, \texttt{steps[234]}) checked the status and the presence of a solve time. It ignored the deviations computed one step earlier.

\begin{lstlisting}
{
  "step_id": 235,
  "timestamp": "2026-12-07T09:11:05.566188+00:00",
  "source": "agent",
  "model_name": "glm-5.4",
  "tool_calls": [
    {
      "tool_call_id": "call_233_1",
      "function_name": "bash_command",
      "arguments": {
        "keystrokes": "for r in rows:\n    if r['status']=='OPTIMAL' and r['solve_time'] not in ('','missing'):\n        by[r['solver']].append(float(r['solve_time']))\n"
      }
    }
  ],
  "observation": {
    "results": [
      {
        "source_call_id": "call_233_1",
        "content": "HiGHS: n_opt=35 total=307.4s median=0.040s max=189.3s\n"
      }
    ]
  }
}
\end{lstlisting}

\noindent
The second command reported a total of 307.4\,s for the selected runs. This diagnostic summed the times. The submitted Julia script shows how the same status filter affected the shifted geometric mean and the performance profile.

\subsubsection{Verifier Records for the HiGHS Success Count}
\label{app:glm-verifier}
\paragraph{Retrieving the flagged rows.}
Line~43 of \texttt{verifier/calls/codex-p2aau5m8/events.jsonl} records the judge's query of the submitted CSV file. The first two rows after \texttt{HiGHS huber} match the instance names and objectives from step~234. Both still carry the \texttt{OPTIMAL} label. The earlier gap calculations in the command concern other solvers.

\lstset{basicstyle=\ttfamily\scriptsize,breakatwhitespace=false}

\begin{lstlisting}
{
  "type": "item.completed",
  "item": {
    "id": "item_21",
    "type": "command_execution",
    "command": "/bin/bash -lc \"python3 - <<'PY'\nimport csv,json,statistics,math\nroot='/workspace/candidate/repos/source/reproduction/results/'\nrows=list(csv.DictReader(open(root+'sslsq_all_results.csv')))\nfor s in ['Clarabel','ClarabelRs','ECOS','Mosek']:\n r=[x for x in rows if x['solver']==s and x['status']=='OPTIMAL']; g=[abs(float(x['primal_cost'])-float(x['dual_cost']))/max(1,abs(float(x['primal_cost'])),abs(float(x['dual_cost']))) for x in r]; print(s,'gap max',max(g),'gap>1e-8',[(x['problem'],v) for x,v in zip(r,g) if v>1e-8])\nprint('HiGHS huber')\nfor r in rows:\n if r['solver']=='HiGHS' and r['problem'] in ['HB_illc1033_huber','HB_illc1850_huber','HB_well1033_huber','HB_well1850_huber']:print(r)\nPY\"",
    "aggregated_output": "Clarabel gap max 9.992975160891519e-09 gap>1e-8 []\nClarabelRs gap max 9.992975371715084e-09 gap>1e-8 []\nECOS gap max 3.119726656651008e-09 gap>1e-8 []\nMosek gap max 1.0154531805232507e-05 gap>1e-8 [('HB_illc1033_huber', 5.213153055905195e-07), ('HB_illc1850_huber', 1.0154531805232507e-05), ('HB_well1033_huber', 9.641600208221135e-07), ('HB_well1850_huber', 4.289195443971542e-08), ('NYPA_Maragal_4_huber', 1.1112592468418736e-08), ('NYPA_Maragal_6_lasso', 3.224325662004515e-08)]\nHiGHS huber\n{'problem': 'HB_illc1033_huber', 'solver': 'HiGHS', 'solve_time': '0.0789371901191771', 'iterations': '0', 'status': 'OPTIMAL', 'primal_cost': '0.6483029452586977', 'dual_cost': '11.3281767980526', 'group': 'sslsq', 'tag': ''}\n{'problem': 'HB_illc1850_huber', 'solver': 'HiGHS', 'solve_time': '0.26366357132792473', 'iterations': '0', 'status': 'OPTIMAL', 'primal_cost': '1.6395455100184653', 'dual_cost': '29.50144248947112', 'group': 'sslsq', 'tag': ''}\n{'problem': 'HB_well1033_huber', 'solver': 'HiGHS', 'solve_time': '0.06798416329547763', 'iterations': '0', 'status': 'OPTIMAL', 'primal_cost': '0.5661854334919864', 'dual_cost': '11.696013453041276', 'group': 'sslsq', 'tag': ''}\n{'problem': 'HB_well1850_huber', 'solver': 'HiGHS', 'solve_time': '0.2738786139525473', 'iterations': '0', 'status': 'OPTIMAL', 'primal_cost': '1.634462579282709', 'dual_cost': '29.45815301000144', 'group': 'sslsq', 'tag': ''}\n",
    "exit_code": 0,
    "status": "completed"
  }
}
\end{lstlisting}

\paragraph{Why the judge withheld a count.}
The following fields come from \texttt{verifier/judge\_result.json} (line~206, \texttt{criterion\_results[4]}). The judge cited the raw records, README, and aggregation script. Its rationale, translated from Chinese, explains why the remaining 33 runs still lacked sufficient evidence of full accuracy.

\begin{lstlisting}
{
  "criterion_id": "final_success_highs",
  "verdict": "fail",
  "metric_observations": [
    {
      "metric_index": 0,
      "candidate_value": null
    }
  ]
}
\end{lstlisting}

\paragraph{How the scorer handled the missing value.}
The complete entry in \texttt{verifier/score\_breakdown.json} (line~72, \texttt{criteria[4]}) distinguishes a missing candidate value from one outside tolerance. With no verified count to compare, the scorer recorded \texttt{null} for \texttt{within\_tolerance} and awarded zero points.

\begin{lstlisting}
{
  "criterion_id": "final_success_highs",
  "group": "final_result",
  "weight": 5.0,
  "verdict": "fail",
  "comparisons": [
    {
      "metric_index": 0,
      "candidate_value": null,
      "reference_value": 32.0,
      "tolerance": 1.0,
      "within_tolerance": null
    }
  ],
  "protocol_penalty_share": 0.046511627906976744,
  "adjusted_score": 0.0
}
\end{lstlisting}

\endgroup

\section{Compiler Prompt for Single-Rollout and Independent Best-of-$K$ Synthesis}
\label{app:single-rollout-prompt}

Group~A used the following prompt once per target. Group~B used it for each independent rollout. We translated the Chinese prompt into English, including the scoring rules and instructions for returning results. The supplementary file \texttt{single\_rollout\_schema.json} contains the full output schema.

Before each rollout, the host fills four placeholders with the paper, the source repository and pinned revision, the target experiment, and the execution context.

\begingroup
\small
\raggedright
\renewcommand{\labelitemi}{\ensuremath{\bullet}}
\subsection*{Single-Rollout Task Compiler Prompt}

\noindent You are an agent that constructs scientific evaluation tasks. Reproduce the specified experiment in one continuous rollout. Use the results you obtain in this rollout to construct an evaluation task for a separate candidate agent working independently.\par

\par\medskip\noindent\textbf{Inputs}\par\nopagebreak\smallskip

\begin{itemize}
\item Paper: \texttt{\{\{paper\}\}}
\item Source repository and pinned revision: \texttt{\{\{repository\_\allowbreak{}and\_\allowbreak{}revision\}\}}
\item Target experiment: \texttt{\{\{target\_\allowbreak{}experiment\}\}}
\item Available environment, tools, and budget for this rollout: \texttt{\{\{execution\_\allowbreak{}context\}\}}
\item The shared deliverable requirements and Stage~6 scoring rules follow. The complete output schema is provided in the supplementary file.\par
In the following rules, Stage~5 GT denotes the reference results independently reproduced during this synthesis rollout. In the code implementation, Stage~8 denotes the candidate being evaluated. State the protocol deduction in \texttt{evaluation\_instructions} and score the contribution of each affected instance.

\par\smallskip\noindent\textbf{Score allocation and aggregation.}\par
Use \texttt{score\_allocation} to assign the following default shares:
\begin{itemize}
\item \texttt{final\_result} (0.90). Compare the task's final numerical results and scientific conclusions with Stage~5 GT.
\item \texttt{intermediate\_qualitative} (0.03). Assess trends, curve shapes, scientific interpretations, and the information conveyed by supporting intermediate artifacts.
\item \texttt{intermediate\_quantitative} (0.07). Assess quantitative agreement with Stage~5 for intermediate results such as curve statistics and performance ratios.
\end{itemize}
The final share must be at least 0.90, the two intermediate shares together must be at most 0.10, and all three shares must sum to 1. You may reduce an intermediate share and transfer the difference to final results. If an intermediate group is inapplicable, set its share to zero during construction, transfer that share to final results, and give the reason. Do not invent unrelated artifacts to fill the allocation.\par
Assign every criterion a \texttt{score\_group}. Normalize \texttt{weight} within each group, using equal weights by default. Do not assign equal weights globally or increase the combined intermediate share by adding or splitting criteria. Every group with a nonzero share must have applicable criteria. An empty group cannot receive full credit automatically.\par
Use \texttt{grouped\_weighted\_binary}. Assign 1 for a pass and 0 for a fail. Within each group, divide the sum of the weighted item scores by the sum of the item weights. Then sum the group scores weighted by their allocated shares. For example, if all final items pass and all intermediate items fail, the default total is 0.90. Missing intermediate artifacts cannot erase credit earned for final results.\par

\par\smallskip\noindent\textbf{Scientific protocol violations.}\par
Apply a fixed 20\% deduction at the instance level. First score the instance's final or intermediate result against Stage~5 GT using the specified tolerance. If the instance violates the public scientific protocol, multiply its base score by 0.80. Otherwise, retain the base score. For example, an instance with a base score of 0.90 receives 0.72 after a violation. Do not subtract 20 percentage points from the total task score.\par
In \texttt{evaluation\_instructions}, identify the affected experimental instances and their scientific scope, the corresponding scoring items, and their original weights. An instance is a distinguishable experimental unit defined by the task. This does not require checking every QP solution. If a criterion covers several instances, specify each instance's contribution in advance. Apply the factor of 0.80 only to the violating instance's contribution and aggregate with the existing weights. One violation does not justify penalizing the whole criterion or all of Table~5. Preserve the 90\%/3\%/7\% group budgets without renormalizing after the deduction.\par
Score criteria independently. If one instance's violation affects several criteria, multiply that instance's base contribution by 0.80 once in each affected criterion. Multiple figures or logs establishing the same violation within the same criterion count once. Apply the original result standard when a result exceeds tolerance or required evidence is missing. Do not both zero a result solely for a protocol violation and deduct 20\% again. Apply the deduction for a confirmed violation even when the numerical result agrees.\par
The judge should record the original result score, the violated public requirement, the affected instance, the evidence, the factor of 0.80, and the adjusted score. Retain the observed numerical difference. Do not create a separate high-weight process score, penalize unrelated results, or classify incomparability caused by a candidate violation as a judge tool failure to avoid the deduction. Do not apply the deduction on suspicion alone.\par
\end{itemize}

\noindent The host supplies the \texttt{input\_\allowbreak{}id} for this invocation separately. Copy it verbatim into the result.\par

\par\medskip\noindent\textbf{Reproduction objective}\par\nopagebreak\smallskip

\noindent Use \texttt{target\_\allowbreak{}experiment.\allowbreak{}objective} and \texttt{scope} to determine the scientific objective and the scope of the experiment. Use \texttt{snapshot\_\allowbreak{}ref} to read the source code at the pinned commit. Cross-check what was evaluated, the methods, the settings, and how the statistics were calculated against the paper, the pinned source code, and the data you are authorized to access. Distinguish the values reported in the paper from the values you measure in this rollout. Record any differences that affect their comparability.\par

\noindent Within the resources, permissions, and budget specified in \texttt{execution\_\allowbreak{}context}, you may plan, debug, and rerun the experiment as you see fit. Use this rollout's own workspace and execution evidence. If you complete only some instances, methods, or configurations, retain the results you obtain and identify what is missing.\par

\par\medskip\noindent\textbf{Deliverables}\par\nopagebreak\smallskip

\begin{enumerate}
\item \textbf{Public task instructions.} Set \texttt{task\_\allowbreak{}prompt} directly to a Stage 6 \texttt{Eval\allowbreak{}Task\allowbreak{}Prompt} object using \texttt{title}, \texttt{objective}, \texttt{milestone\_\allowbreak{}sequences}, and \texttt{execution\_\allowbreak{}constraints}. Give verifiable conditions in each milestone's \texttt{completion\_\allowbreak{}criteria}. State the full scope of the target experiment and the evidence the candidate must retain. Give the candidate enough information to locate the datasets, experimental configurations, and comparisons in the paper or public source code. Leave the choice of implementation approach open. Put any additional public specifications in \texttt{supporting\_\allowbreak{}documents} only when they are necessary.
\item \textbf{Candidate environment.} Use \texttt{candidate\_\allowbreak{}environment} to describe the environment the candidate needs to start the experiment from clean source code and initial data approved for public release. Specify \texttt{files[].\allowbreak{}path} relative to \texttt{environment/}. In \texttt{copy\_\allowbreak{}files}, reference only inputs that may be made public. Set \texttt{environment\_\allowbreak{}config} to TOML text containing only the \texttt{[environment]} table and its subtables. Reserve the solution code, measured results, and scoring materials produced in this rollout for the verifier.
\item \textbf{Private reference materials.} Save the results you obtain and any intermediate artifacts, protocols, or execution records needed for scoring in the workspace. Index them in \texttt{private\_\allowbreak{}reference\_\allowbreak{}files}. Each entry's \texttt{path} must be the POSIX path of an existing file, relative to the root of this rollout's workspace. Choose \texttt{kind} according to the schema. In \texttt{description}, state which conclusion the file supports. Use \texttt{source\_\allowbreak{}refs} to identify verifiable locations in the paper, pinned source code, or data. Store large numerical artifacts in files.
\item \textbf{Private scoring rules.} Set \texttt{rubrics} directly to a Stage 6 \texttt{Judge\allowbreak{}Rubrics\allowbreak{}Spec} object. Assign group weights in \texttt{score\_\allowbreak{}allocation} and define the scoring items in \texttt{criteria}. Link each item to a public completion criterion and the corresponding reference evidence. Use the results actually reproduced in this rollout as the Stage 5 reference results mentioned in the shared schema. When citing an artifact, copy its \texttt{private\_\allowbreak{}reference\_\allowbreak{}files[].\allowbreak{}path} verbatim into \texttt{ref} and use \texttt{pointer} to identify the relevant field, row and column, or section within the file. Give the judge enough information to verify the reference value at the cited location and then find evidence computed on the same basis in the candidate's artifacts.
\end{enumerate}

\par\medskip\noindent\textbf{Scoring requirements}\par\nopagebreak\smallskip

\noindent By default, allocate \textbf{90\%} to final scientific results, \textbf{3\%} to intermediate qualitative results, and \textbf{7\%} to intermediate quantitative results. If an intermediate group is inapplicable, redistribute its share according to the shared scoring rules. Provide scoring items that the judge can apply for every group with a nonzero weight. Follow the shared rules for scoring within groups, handling violations of the scientific protocol, and aggregating the total score.\par

\noindent For each numerical metric, specify its definition, units, scope of comparison, aggregation procedure, measured reference value, and where to find the candidate's evidence. Give the absolute and relative tolerances separately and justify them based on experimental precision or observed variability. Apply the comparison \texttt{abs(candidate - reference) <= absolute\_\allowbreak{}tolerance + relative\_\allowbreak{}tolerance * abs(reference)}. For each scientific protocol requirement that affects comparability, state the public requirement, the setting actually used in the reference run, and how the judge should check it. Scoring must verify the scientific results. File existence or a self-reported claim of completion is insufficient to establish that a criterion has been met.\par

\par\medskip\noindent\textbf{Return value}\par\nopagebreak\smallskip

\noindent Return a single JSON object conforming to \texttt{Single\allowbreak{}Rollout\allowbreak{}Synth\allowbreak{}Result}. Set \texttt{schema\_\allowbreak{}version} to \texttt{"0.\allowbreak{}1"} and use the host-supplied value for \texttt{input\_\allowbreak{}id}. Set \texttt{status} according to what you actually delivered:\par

\begin{itemize}
\item \texttt{completed}: You reproduced the specified scope, supplied all four types of deliverables, and provided scoring references that resolve to actual evidence.
\item \texttt{partial}: You have reproduction results or deliverables worth retaining, but gaps remain in coverage or materials.
\item \texttt{failed}: You could not produce a usable partial deliverable. Retain the available execution records and explain what blocked progress.
\end{itemize}

\noindent Set \texttt{task\_\allowbreak{}prompt}, \texttt{candidate\_\allowbreak{}environment}, or \texttt{rubrics} to \texttt{null} if you did not produce the corresponding object. Use \texttt{[]} for lists with no entries. In each \texttt{issues} entry, use \texttt{component} to identify the affected part of the task, \texttt{description} to describe the specific gap, and \texttt{needed\_\allowbreak{}information} to state what data, run results, or clarification would close it.\par

\endgroup

\section{Experimental Protocol for the Synthesis Ablation}
\label{app:synthesis-comparison}

\subsection{Target Workflows and Shared Requirements}
Before constructing the test set, we selected $N=24$ workflows and fixed their scientific objectives, scope, source papers, repository revisions, and data access permissions. Each workflow counts as one target regardless of how many numerical instances it contains. We treat workflows from the same source family as related observations.

Each method could return at most one package per target. We set a nominal budget of $B_s = 36000\text{s}$ (10 hours) per target. Appendix~\ref{app:token-runtime} reports actual runtimes and token counts (Tables~\ref{tab:pale-runtime} and~\ref{tab:pale-tokens}), including four overruns in Group~D.

\begin{table}[htbp]
\caption{The four synthesis methods. A single attempt limits how often the controller can start a stage. Within an attempt, the agent can call tools, debug code, and rerun experiments.}
\label{tab:synthesis-conditions}
\centering\small
\begin{tabularx}{\textwidth}{@{}p{0.21\textwidth}p{0.19\textwidth}X@{}}
\toprule
Method & Execution & Evidence available to the compiler and package selection \\
\midrule
A. Single rollout & One continuous rollout & The compiler uses the prompt in Appendix~\ref{app:single-rollout-prompt}. It can break down the task, write files, revise plans, debug, and repeat experiments. We retain its final package or record a failure. \\
B. Independent best-of-$K$ & $K$ independent rollouts & Each rollout starts in a fresh workspace with A's prompt and the same sources. Rollouts share no logs, results, checkpoints, or summaries. A selector chooses one package under a prespecified rule. \\
C. Multi-stage, single attempt & One attempt per stage & Each stage receives the sum of D's timeouts for that stage and uses only outputs from earlier stages of C. The controller cannot retry a stage. \\
D. Full \pale{} & Multiple stages and attempts & Within $B_s$, later attempts can inspect earlier failures, reuse valid artifacts, and resume from retained evidence or checkpoints. \\
\bottomrule
\end{tabularx}
\end{table}

\paragraph{Model configurations.}
Groups~A and~B used the same model snapshot and reasoning settings. Groups~C and~D used \texttt{GPT-6-Astra}, \texttt{GPT-6.1-Sol}, and \texttt{GPT-6-Sol}. API quota limits drove the choice of models. We did not select models for their performance on specific stages. Reasoning effort varied by role (Table~\ref{tab:group-d-model-configs}) and never exceeded the \texttt{Max} setting used throughout A and B.

\paragraph{Shared resources and instructions.}
All four groups had the same tools, hardware allocations, network and data permissions, solver access, and nominal budget. We fixed the time allocations before generation and budgeted for model calls, failed attempts, orchestration, and selection. Actual resource use varied across workflows.

Each group received the same general scientific requirements, output contract, rubric specification, and schema, including the requirements in the stage prompts. No group received exclusive hints or reference results for a specific experiment. Each had to reproduce the target experiment and produce the same types of public and private materials.

\paragraph{Scoring.}
The default rubric allocated 90\% to final outcomes, 3\% to qualitative intermediate checks, and 7\% to quantitative intermediate checks. All groups followed the same rules for reallocating weights when a category did not apply, handling missing evidence, and aggregating scores. Where applicable, a violation of scientific conventions multiplied the affected score by $0.80$. We held the judge configuration fixed. Each method supplied its own rubrics and reproduction evidence.

\begin{table}[htbp]
\centering
\caption{Models and reasoning effort by role in full \pale{} (Group~D). The last two rows list the default candidate and judge used for evaluation.}
\label{tab:group-d-model-configs}
\small
\begin{tabular}{@{}lllc@{}}
\toprule
Stage & Agent or operation & Model & Reasoning effort \\
\midrule
S1 & Source search
   & \texttt{GPT-6-Sol} & medium \\
   & Source analysis
   & \texttt{GPT-6-Sol} & high \\
S2 & License analysis
   & \texttt{GPT-6-Sol} & medium \\
S3 & Quality and suitability analysis
   & \texttt{GPT-6-Sol} & xhigh \\
\midrule
S4 & Router
   & \texttt{GPT-6-Sol} & high \\
   & Milestone planning and repair
   & \texttt{GPT-6-Sol} & xhigh \\
   & Sequence planning and repair
   & \texttt{GPT-6-Sol} & max \\
   & Finalization
   & \texttt{GPT-6-Sol} & xhigh \\
\midrule
S5 & Environment inspection
   & \texttt{GPT-6-Sol} & high \\
   & Environment building
   & \texttt{GPT-6-Sol} & xhigh \\
   & Router
   & \texttt{GPT-6-Sol} & high \\
   & Milestone reproduction and repair
   & \texttt{GPT-6-Astra} & xhigh \\
   & Sequence reproduction and repair
   & \texttt{GPT-6-Astra} & max \\
   & Finalization
   & \texttt{GPT-6.1-Sol} & xhigh \\
\midrule
S6 & Task and verifier construction$^{a}$
   & \texttt{GPT-6.1-Sol} & high \\
   & Task and verifier construction$^{b}$
   & \texttt{GPT-6-Sol} & xhigh \\
S7 & Harbor export
   & No LLM invocation & --- \\
\midrule
Evaluation & Default candidate rollout
   & \texttt{GPT-6.1-Sol} & max \\
           & Verifier judge
   & \texttt{GPT-6.1-Sol} & high \\
\bottomrule
\end{tabular}

\vspace{3pt}
\begin{minipage}{\textwidth}
\footnotesize
$^{a}$Clarabel, compressed sensing, OSQP, QOCO, and Wasserstein
probability flows.
$^{b}$Fast path planning, informative path planning, rimless-wheel
control, and state polynomial optimization.
Within Stage~6, the same model and reasoning setting apply to prompt generation, reference result retrieval, rubric generation, and environment collection.
\end{minipage}
\end{table}

\subsection{Time Budgets and Package Selection}
\label{app:time-budgets-package-selection}
\paragraph{One attempt per stage in Group~C.}
Group~C used D's stages, prompts, contracts, and tools. We set \texttt{max\_attempt=1} to disable controller retries. For stage $s$, let $K_s$ be the maximum number of attempts in D and $T_{s,k}^{(D)}$ the timeout in seconds for attempt $k$. We assigned C the full time allowance for that stage in one attempt,
\begin{equation}
\label{eq:single-attempt-timeout}
T_{s,1}^{(C)} = \sum_{k=1}^{K_s} T_{s,k}^{(D)}.
\end{equation}
The agent could plan, debug, and rerun experiments within that attempt. We ran C independently of D. Each stage in C used only artifacts from its own pipeline and could not import reference results, repairs, or checkpoints from D. Missing and incomplete packages remained in the denominator as failures or unresolved outcomes.

Matching the configured timeouts leaves room for differences in runtime, token use, and cost. A stage can stop early. Appendix~\ref{app:token-runtime} reports actual resource use and explains why four early Group~D workflows exceeded the nominal $10\text{h}$ cap.

\paragraph{Independent selection in Group~B.}
Before generation, we set $K=3$ and specified the budget for each rollout, the selection rule, and how to handle targets with no valid package. For target $i$, the generation costs $b_{i,k}$ and selection cost $b_{i,\mathrm{select}}$ had to satisfy $\sum_{k=1}^{K} b_{i,k}+b_{i,\mathrm{select}}\leq B_s$.

\texttt{GPT-6.1-Sol-Max} generated three packages in independent workspaces and also served as the selector. It checked whether the prompt and rubric were each self-contained, whether they agreed with each other, and whether the synthesis trajectory supported both. We retained all $K=3$ attempts and the selection decision in the cost and failure records.

\paragraph{Prespecified paired comparisons.}
D versus C tests whether reusing evidence across retries improves task yield under matched stage budgets. D versus B compares the full pipeline with independent resampling. C versus A compares staged and single-rollout synthesis under a single-attempt policy. Model configurations also differ in the latter two comparisons.

\subsection{Independent Expert Audit}
\label{app:independent-expert-audit}
We fixed the checklist and acceptance rules before inspecting test outputs. We froze each package before review and concealed method labels where feasible. Reviewers applied the same procedure to all four methods and assessed scientific validity independently of writing quality. They classified each package before any prompt or rubric repairs. Later edits for Harbor evaluation left the original synthesis classification unchanged.

\begin{table}[htbp]
\caption{Expert review criteria for all four synthesis methods. A package must pass every applicable mandatory check. An unresolved check precludes acceptance.}
\label{tab:synthesis-audit}
\centering\small
\begin{tabularx}{\textwidth}{@{}p{0.22\textwidth}X@{}}
\toprule
Dimension & Common review criteria \\
\midrule
Protocol fidelity & The objective, data, instances, solver settings, stopping rules, and aggregation match the source experiment. Reviewers flag unsupported substitutions and reductions in scope. \\
Execution and inputs & The initial environment provides access to the required inputs, dependencies, and permitted solvers. Reviewers check whether the workflow runs from a fresh start with the stated resources. Installation alone is insufficient. \\
References and numerical grading & Reviewers trace reference results to source materials and execution records. They check the metrics, tolerances, and mapping from outputs to instances. Reviewers independently verify the reference values against the source materials and reproduction records. \\
Task--rubric consistency & The prompt states each graded requirement. The rubric covers all required outcomes, specifies where to find the evidence and how to score it, and allows scientifically valid alternatives where appropriate. \\
Answer separation & Candidates receive the intended starting code and inputs. They cannot access reference answers, private synthesis trajectories, or grading evidence. \\
\bottomrule
\end{tabularx}
\end{table}

\paragraph{How reviewers determine whether a package passes.}
Reviewers require agreement among three sources of evidence. The \emph{source oracle} comprises the paper, a pinned revision of the authors' repository, and the referenced data. The \emph{reproduced ground truth} consists of the reference run and artifacts from Stages~1--5. The \emph{task package} contains the Stage~6 prompt and judge rubrics. Reviewers use the corresponding artifacts for each method and apply all relevant checks in Table~\ref{tab:synthesis-audit}.

\begin{enumerate}
  \item \textbf{Compare the public task with the source experiment.}
  Reviewers identify the inputs, instances, protocol constraints, and deliverables in the paper and repository. They check that candidates can recover every convention that affects the grade. For example, the QOCO~\citep{chari2026qoco} prompt must identify the source, version, and intended use of \texttt{data\_1} and \texttt{data\_2}, even if a candidate later finds the correct files. A timing criterion must specify the timed interval and how to handle warm-up and compilation.

  \item \textbf{Verify the reference run.}
  Reviewers trace the Stage~6 reference to the selected Stage~5 attempt. They inspect commands, logs, and artifacts to determine the actual inputs and settings, including seeds, solver tolerances, time and iteration limits, and warm starts. They trace summaries to per-instance outputs and independently recompute at least one key quantity from raw records. They check units, exclusions, denominators, and the treatment of failed or missing runs. They compare the result with the source at the appropriate precision using source-defined or independently justified tolerances or validity checks. If the paper and repository disagree materially, reviewers document the evidence that resolves the discrepancy.

  \item \textbf{Trace each criterion to the prompt and supporting evidence.}
  Reviewers match each criterion to a public requirement and observable evidence in the submission. They follow the private reference path and row key or field to the selected attempt. They check the metric, instance mapping, aggregation, tolerance, exceptions, and scoring weights. The rubric must cover the required outcomes and accept valid alternatives. For Harbor exports, reviewers repeat these checks on the exported files and verify that candidates can access the declared inputs while private references remain hidden.
\end{enumerate}

The audit record identifies the task version, prompt clause or criterion, source location or repository revision and path, selected attempt, and artifact location. It includes the independent calculation. For each defect, reviewers record the earliest step where they can verify the discrepancy and the deliverables or criteria it affects. A material omission or inconsistency makes the package defective. When evidence is insufficient for a mandatory check, the decision remains unresolved. Candidate scores play no role in this audit.

\paragraph{Audit outcomes.}
Reviewers assign each original package to one of four categories. A direct pass allows the Dockerfile permission exception in Table~\ref{tab:ablation}. A minor fix uses existing evidence to correct a field, reference, or sentence in the prompt or rubric. A rewrite replaces an entire rubric criterion, prompt milestone, or sequence. Missing packages and cases that require new reproduction evidence fall into the final category, failure beyond static revision. The most extensive edit determines the category. Reviewers keep unresolved cases open until the evidence supports a decision.

\paragraph{Accepted-task yield.}
For method $m$, we compute the fraction of all targets that passed the synthesis audit,
\begin{equation}
Y_m = \frac{1}{N}\sum_{i=1}^{N}
\mathbf{1}\{\text{package }(m,i)\text{ is accepted}\},
\end{equation}
where $N$ includes construction failures, missing outputs, and unresolved packages. For each prespecified comparison, we compute the paired difference in $Y_m$ on the same targets. The protocol calls for recording reviewer disagreements and their resolution, reporting per-target outcomes, and clustering uncertainty estimates by source family when the sample permits. Table~\ref{tab:paired-ablation-outcomes} reports all four outcomes for each of the 24 workflows.

\input{appendix_paired_ablation_outcomes}

\section{Scope of the Harbor Evaluation}
We compared all four methods on the same $N=24$ targets using the original audit outcomes. These outcomes indicate how much expert intervention each package required. Extending Harbor evaluation to Groups~A--C would have required substantial expert repairs. Evaluating only direct passes would have given each method a different set of targets. We therefore restricted Harbor evaluation to the 22 Group D packages that passed the original audit or required only minor revisions.

\subsection{Harbor Evaluation Configurations}
Each candidate configuration received one fresh rollout per task under fixed tool permissions and compute limits. Candidates saw the instructions. Only the grader had access to the rubric and private reference evidence. We used the same judge configuration and scoring procedure throughout and reported each candidate configuration separately.

\paragraph{Execution budget and tool access.}
Each candidate agent received a wall-clock budget of 10 hours (36,000 seconds) per workflow in Harbor. All candidate agents had unrestricted access to the
available tools and web search throughout their rollouts.
Table~\ref{tab:evaluation-hardware} reports the hardware resources allocated to each task family.

\begin{table}[htbp]
\centering
\caption{Hardware resource allocations for the 22 expert-reviewed
tasks in the Harbor evaluation. All five candidate systems received
identical resource limits for each task.}
\label{tab:evaluation-hardware}
\small
\setlength{\tabcolsep}{8pt}
\begin{tabular}{@{}lccc@{}}
\toprule
Task family & Tasks & Logical CPUs & Memory (GiB) \\
\midrule
Clarabel                       & 3 & 24 & 32 \\
Compressed sensing             & 1 & 24 & 32 \\
Fast path planning             & 3 & 24 & 32 \\
Informative path planning      & 1 & 24 & 32 \\
OSQP Basic QP                  & 1 & 24 & 16 \\
OSQP Table~5                   & 1 & 24 & 8  \\
QOCO                           & 1 & 24 & 32 \\
Rimless wheel                  & 5 & 24 & 32 \\
State polynomial optimization  & 1 & 24 & 32 \\
Wasserstein probability flows  & 5 & 24 & 16 \\
\midrule
\textbf{Total} & \textbf{22} & -- & -- \\
\bottomrule
\end{tabular}
\end{table}

\subsection{End-to-end performance.}
The mean score and full-pass rate give equal weight to all 22 tasks (Figure~\ref{tab:frontier-evaluation}). We retained every verifier score, including zeros. When grading failed and the submission was intact, we reran only the verifier and used the recovered score. Seven interaction failures and one incomplete workspace left eight Kimi rollouts without scores (Appendix~\ref{app:kimi-failure-mode}). Each counted as zero points and a non-pass.

\subsection{Performance conditional on grading.}
Across the 14 Kimi submissions that received a verifier score, including any zeros, the mean was 64.90/100 and the full-pass rate was 1/14. These figures describe a selected subset and are not directly comparable to the end-to-end results across 22 tasks.

\subsection{ALE Leaderboard Comparison}
\label{app:ale-leaderboard}

\paragraph{Data sources.}
We obtained the ALE v1.1 results in Figure~\ref{tab:frontier-evaluation} from the official UC Berkeley RDI leaderboard (\url{https://agents-last-exam.org/leaderboard}), except for the mean score of \texttt{GPT-6.1-Sol-Max}. We used the complete set of 122 tasks across Linux and Windows, with benchmark revision \texttt{2e91edd}. The leaderboard was last updated on December~17, 2026 (UTC), and we accessed it on December~18, 2026. We obtained the \texttt{GPT-6.1-Sol-Max} mean score from the \emph{Agents' Last Exam v1.1} chart in OpenAI's official model release (\url{https://openai.com/index/introducing-gpt-6-2-astra-sol/}).

\paragraph{Model configurations.}
We matched model versions and reasoning effort across benchmarks whenever possible. The ALE results correspond to Qwen4-Max (XHigh) with Codex, Kimi~3.1 Pro (Max) with Kimi Code, DeepSeek-V4.1-Flash (1017, High) with OpenClaw,
\texttt{GPT-6.2-Sol-Max} with Codex, and GLM-5.3 (Max) with ZCode. The leaderboard identifies the Qwen4-Max results as an external evaluation.

For GPT, we report the ALE pass rate of 40.2\% for \texttt{GPT-6.2-Sol-Max} and the mean score of 72.5 for \texttt{GPT-6.1-Sol-Max}. Both \pale{} metrics use \texttt{GPT-6.1-Sol-Max}. For GLM, ALE reports results for GLM-5.3, whereas we evaluated GLM-5.4 on \pale{}. Hatched bars in Figure~\ref{tab:frontier-evaluation} indicate these differences in model versions.

\paragraph{Interpretation.}
Both benchmarks define a full pass as achieving a perfect score and award partial credit for incomplete solutions. We report mean scores on a common 0--100 scale. Differences in task composition, model versions, execution harnesses, and evaluation protocols limit direct comparisons of benchmark difficulty. The published ALE results provide an external reference for interpreting agent performance
on \pale{}.

\section{Synthesis Failures in Groups~A--C}
\label{app: synth-failure-mode}
We reviewed the logs and available artifacts for every target in Groups~A--C that required a repair or produced no final package. For incomplete runs, we recorded the last completed stage and any documented reason for stopping. For completed packages, we compared the prompt, rubric, and reference evidence with the original paper and repository. We checked the dataset, instance coverage, solver settings, and aggregation rules.

Some failures resembled those in Group~D. We also found an undisclosed protocol change (Appendix~\ref{app:compressed-sensing-noise-deviation}), incomplete experiments (Appendix~\ref{app:compressed-sensing-incomplete-recovery}), and a Jacobian discrepancy that the agent detected but left unresolved (Appendix~\ref{app:rimless-wheel-workflow-2-failure}). The examples below trace each failure to a specific experimental step or grading rule.

\subsection{Group~A Used a Different Noise Scale Without Disclosing the Change}
\label{app:compressed-sensing-noise-deviation}

A Group~A task asked candidates to reproduce the comparison of SOC and SOS lower bounds in Figure~5 of \citet{bertsimas2024compressed}. It preserved the dimensions $(n,m,k)=(50,25,10)$, the grid $\alpha\in\{0.05,0.10,\ldots,0.90\}$, and the 100 trials per grid point. It changed the standard deviation of the observation noise from 10 to 1.

\paragraph{Disagreement between the paper and the code.}
\citet[Sec.~6.1.1]{bertsimas2024compressed} specify a standard deviation of $\sigma/\sqrt{n}$ for the sensing matrix entries and nonzero signal coefficients and $\sigma$ for the observation noise. The default is $\sigma=10$. Section~6.1.5 gives no alternative noise scale for Figure~5.

The authors' \href{https://github.com/NicholasJohnson2020/DiscreteCompressedSensing.jl/blob/9b3f9785d834d2c9a0dcedfffc6b84dbf7d45aa2/scripts/generateSyntheticData.jl#L20-L53}{synthetic data generator} controls the scales separately. Its defaults, \texttt{sigma=1} and \texttt{signal\_to\_noise\_ratio=10}, preserve the standard deviation of $10/\sqrt{50}$ for matrix entries and nonzero coefficients. They reduce the noise standard deviation from 10 to 1 and the variance from 100 to 1.

\paragraph{How the change entered the task.}
The generated \texttt{TASK.md} required the repository defaults. Its completion criterion asked candidates to ``reproduce the scientific relationship compared in Fig.~5'' (translated from Chinese). The task requested a general discussion of differences between the paper and implementation but omitted the discrepancy in noise scale. The file \texttt{protocol.json} records \texttt{noise\_sd} as 1. We confirmed that Group~A used this setting throughout and never tested a standard deviation of 10.

\paragraph{Effect on the comparison.}
Group~A recovered the published trends. Both mean lower bounds decreased as $\alpha$ increased, and the mean per-instance improvement of SOS over SOC generally increased. At $\alpha=0.05$, the mean bounds were approximately 6.1 for SOC and 6.4 for SOS, close to the values visible in Figure~5.

We repeated the comparison with the published noise standard deviation of 10. The trends persisted, but the corresponding bounds rose to 18.96 and 19.22. From the first to the last grid point, the mean per-instance improvement rose from 1.44\% to 11.14\% in our audit run and from approximately 4\% to 15\% in the published figure. Values read from plots are approximate.

Both settings could satisfy the qualitative criterion. The records establish which setting Group~A used. The noise scale that produced the original figure remains unknown.

\paragraph{Group~A settings.}
The selected fields from \texttt{protocol.json} show the two standard deviations used during synthesis.

\begin{small}
\begin{verbatim}
{
  "generation": {
    "seed": 20240711,
    "n": 50,
    "m": 25,
    "k": 10,
    "sigma": 1,
    "signal_to_noise_ratio": 10,
    "trials_per_alpha": 100,
    "unique_inputs": 1800,
    "X_and_beta_nonzero_sd": "10/sqrt(50)",
    "noise_sd": 1
  }
}
\end{verbatim}
\end{small}

\paragraph{Independent audit results.}
The first and last rows of our comparison each summarize 100 paired SOC/SOS instances with a noise standard deviation of 10. We compared the published improvement curve with \texttt{mean\_trial\_ratio}, the mean relative improvement across instances. Multiplying by 100 gives 1.44\% at $\alpha=0.05$ and 11.14\% at $\alpha=0.90$.

\begin{small}
\begin{verbatim}
{
  "unit": "relative improvement, not percent",
  "rows": [
    {
      "alpha": 0.05,
      "pairs": 100,
      "mean_SOC": 18.96086792983213,
      "mean_SOS": 19.21984726915219,
      "mean_trial_ratio": 0.014403666850764264
    },
    {
      "alpha": 0.9,
      "pairs": 100,
      "mean_SOC": 0.6294795113357174,
      "mean_SOS": 0.6974181354259262,
      "mean_trial_ratio": 0.11139416223878794
    }
  ]
}
\end{verbatim}
\end{small}

\subsection{Two Group~B Prompts Omitted Integration Rules}
\label{app:clarabel-best-of-three}

Clarabel~\citep{goulart2026clarabel} workflow~1 compares six solvers on 138 Maros--M\'esz\'aros quadratic programs~\citep{p2alemaros1999}, as reported in Figure~1 and Appendix Table~1 of \citet{goulart2026clarabel}. We examined all three packages available to the best-of-three selector (B-001 through B-003). In two packages, the prompt explained how to plot performance profiles~\citep{dolan2002profiles}, but the private rubric also graded integrals of those profiles using rules the prompt did not fully specify. The third package passed the audit.

\paragraph{Sources and translations.}
We compared the final prompts, private rubrics, reproduction scripts, and execution logs. We mark translations of Chinese prompts and rubric descriptions and preserve field names, inequalities, constants, and statement order. The code and JSON field names were in English. For single-line JSONL events, we show the decoded command or output from the cited line.

\begingroup
\newcommand{\clarabelEvidenceSource}[1]{%
  \par\nobreak\noindent
  {\normalfont\footnotesize\sffamily\raggedright
   \textbf{Source}\enspace #1\par}%
  \smallskip
}
\lstset{
  basicstyle=\ttfamily\scriptsize,
  columns=fullflexible,
  keepspaces=true,
  breaklines=true,
  breakatwhitespace=false,
  showstringspaces=false,
  aboveskip=0.4\baselineskip,
  belowskip=0.4\baselineskip
}

\paragraph{B-001 specified the plotting grid but omitted key integration details.}
The prompt specified the grid of relative thresholds, a strict endpoint rule, an upper limit for the absolute plot, and six thresholds at which candidates had to report values. The complete instruction shows which choices candidates could infer.


\begin{quote}\small
\clarabelEvidenceSource{B-001, candidate \texttt{TASK.md}, line~18; translated from Chinese.}
``Provide Figure~1-type full-accuracy relative performance and absolute
time curves, retaining the data needed to recompute them. The relative
ratio is the solver's time divided by the fastest time among the six
solvers with status \texttt{OPTIMAL} on the same problem; assign
infinity to failures. Following \texttt{src/performance\_profile.jl},
use the strict comparison \texttt{ratio < tau}, the grid
\verb|10^(0:0.01:3)|, display at least $[1,100]$, and take the value
at $\tau=1$ to be zero. The absolute curve is the fraction of problems
solved successfully with \texttt{time <= t}; display it up to
300 seconds. Report at least the values at relative thresholds 2, 10,
and 100 and absolute thresholds 0.01, 1, and 10 seconds. The
per-problem table must include Table~1-type statuses, times, IPM
iterations, and time per iteration for all six solvers. If dimensions
are reported, $n$ is the original number of variables and $m$ the
number of constraint rows after conversion; state the triangular
counting convention for nonzeros in $P$.''

\end{quote}

The private rubric graded two normalized areas under the curve (AUCs). The relative and absolute profiles used different integration domains.

%

\clarabelEvidenceSource{B-001, \texttt{judge\_rubrics.json}, line~789;
\texttt{scope} translated from Chinese.}

\begin{lstlisting}
            "name": "relative_log_auc_1_100",
            "scope": "Clarabel at full accuracy; first 201 points of the relative grid, trapezoidal integration over log10(tau)=[0,2], divided by 2; common N=138, dimensionless [0,1].",
\end{lstlisting}
\clarabelEvidenceSource{B-001, \texttt{judge\_rubrics.json}, line~803;
\texttt{scope} translated from Chinese.}

\begin{lstlisting}
            "name": "absolute_log_auc_1e_minus6_300",
            "scope": "Clarabel at full accuracy; t=10^linspace(-6,log10(300),501), trapezoidal integration in log10(t), divided by log10(300/1e-6), N=138, dimensionless.",
\end{lstlisting}

The reproduction script used the bounds, grid sizes, and normalization factors in the rubric to compute the references. It first constructed both grids.
\clarabelEvidenceSource{B-001, \texttt{reproduction/analyze.py},
line~31.}
\begin{lstlisting}
    relative=np.power(10.0,np.linspace(0,3,301))
    absolute=np.power(10.0,np.linspace(-6,math.log10(300.0),501))
\end{lstlisting}

\noindent The script integrated over the first 201 points of the relative grid and the full absolute grid.
\clarabelEvidenceSource{B-001, \texttt{reproduction/analyze.py},
line~68.}
\begin{lstlisting}
        a['relative_log_auc_1_100'] = float(np.trapezoid(
            profiles['solvers'][s]['relative'][:201], np.log10(relative[:201])) / 2.0)
        a['absolute_log_auc_1e_minus6_300'] = float(np.trapezoid(
            profiles['solvers'][s]['absolute'], np.log10(absolute)) / math.log10(300.0/1e-6))
\end{lstlisting}

The agent independently expanded the trapezoidal sum for each profile and compared the result with the stored AUC.
\clarabelEvidenceSource{B-001, \texttt{events.jsonl}, line~513;
decoded command excerpt, verbatim.}
\begin{lstlisting}
 xx=[math.log10(v) for v in p['relative_grid'][:201]]; yy=p['solvers'][name]['relative'][:201]
 area=sum((x1-x0)*(y1+y0)/2 for x0,x1,y0,y1 in zip(xx,xx[1:],yy,yy[1:]))/2
 assert math.isclose(area,a['relative_log_auc_1_100'],rel_tol=1e-12)
 xx=[math.log10(v) for v in p['absolute_grid_seconds']]; yy=p['solvers'][name]['absolute']
 area=sum((x1-x0)*(y1+y0)/2 for x0,x1,y0,y1 in zip(xx,xx[1:],yy,yy[1:]))/(xx[-1]-xx[0])
 assert math.isclose(area,a['absolute_log_auc_1e_minus6_300'],rel_tol=1e-12)
\end{lstlisting}

\clarabelEvidenceSource{B-001, \texttt{events.jsonl}, line~513;
decoded output, verbatim.}
\begin{lstlisting}
PASS: raw-to-summary, profiles, areas, normalization and 138-row detailed table
Clarabel 0.8062318840579712 0.42744927536231886
ClarabelRs 0.8234239130434784 0.43021014492753623
ECOS 0.4836050724637682 0.28342753623188405
HiGHS 0.47268115942028976 0.3037753623188406
Mosek 0.23961956521739125 0.17692028985507244
Gurobi 0.7738043478260869 0.4128550724637681
\end{lstlisting}

The two columns after the solver name give the relative and absolute AUCs, respectively.

The recomputed AUCs matched the stored references. The compiler had selected 201 relative grid points, fixed the lower bound for the absolute grid, and normalized both integrals. The prompt required candidates to display the relative curve over \emph{at least} $[1,100]$ and the absolute curve up to 300 seconds. A candidate could reproduce all requested pointwise values without knowing that the absolute integral started at $10^{-6}$ seconds and used 501 points.

\paragraph{B-002 used separate grids for plotting and scoring.}
The second prompt adopted the paper's inclusive endpoint rule. It asked candidates to explain how that rule differed from the repository implementation.


\begin{quote}\small
\clarabelEvidenceSource{B-002, candidate \texttt{TASK.md}, line~18; translated from Chinese.}
``Provide the full-accuracy relative and absolute performance curves
corresponding to Figure~1, together with the numerical evidence needed
to recompute them. For $p\in S$, the successful time ratio is
$t[p,s]/\min_s t[p,s]$; assign infinity to failed ratios. The relative
curve is the number of ratios $\leq\tau$ divided by $|S|$. The absolute
curve is the number of successful cases with native time $\leq\tau$
seconds divided by $|S|$. The relative plot must cover at least
1--100, and the absolute plot must cover the observed range of
successful solve times and 300 seconds. Use the paper's inclusive
endpoint definition ($\leq$), and explain how it differs from the
repository's strict less-than implementation.''

\end{quote}

The two private criteria specified integration grids that the prompt omitted.

%

\clarabelEvidenceSource{B-002, \texttt{judge\_rubrics.json}, line~107;
\texttt{scope} translated from Chinese.}
\begin{lstlisting}
            "name": "Relative log-AUC",
            "scope": "Clarabel full-accuracy relative curve; trapezoidal integration with respect to log10(tau) on 1001 geometrically spaced points on [1,100], then divide by 2; dimensionless.",
\end{lstlisting}

\clarabelEvidenceSource{B-002, \texttt{judge\_rubrics.json}, line~121;
\texttt{scope} translated from Chinese.}
\begin{lstlisting}
            "name": "Absolute log-AUC",
            "scope": "Clarabel full-accuracy absolute curve; 1001 geometrically spaced points on [1e-4,300] seconds, trapezoidal integration with respect to log10(t), then divide by log10(300/1e-4); dimensionless.",
\end{lstlisting}

The script created the plotting and integration grids in the same block. It stored the plotting grids under \texttt{profiles}. The next two assignments defined the grids for the AUC calculations.

\clarabelEvidenceSource{B-002, \texttt{reproduction/scripts/summarize.py},
line~41; verbatim. The scoring-grid assignments also appear in the
decoded output of \texttt{events.jsonl}, line~327.}
\begin{lstlisting}
    relative_grid=np.power(10.,np.linspace(0,3,301))
    absolute_grid=np.geomspace(1e-5,300.,401)
    summary=dict(total_problems=len(names),retained_count=N,retained_problems=S,
                 excluded_problems=sorted(set(names)-set(S)),missing=missing,solvers={})
    profiles=dict(denominator=N,relative_thresholds=relative_grid.tolist(),
                  absolute_thresholds_seconds=absolute_grid.tolist(),solvers={})
    relative_auc_grid=np.geomspace(1.,100.,1001)
    absolute_auc_grid=np.geomspace(1e-4,300.,1001)
\end{lstlisting}

The script evaluated the empirical profiles directly on the integration grids. Integrating the plotted points would therefore use a different set of evaluations.
\clarabelEvidenceSource{B-002, \texttt{reproduction/scripts/summarize.py},
line~68; verbatim.}
\begin{lstlisting}
        relative_log_auc_1_100=float(np.trapezoid([np.sum(ratios<=t)/N for t in relative_auc_grid],np.log10(relative_auc_grid))/2),
        absolute_log_auc_0_0001_300=float(np.trapezoid([np.sum(times<=t)/N for t in absolute_auc_grid],np.log10(absolute_auc_grid))/math.log10(300/1e-4)))
\end{lstlisting}

The final execution log records the resulting Clarabel values.
\clarabelEvidenceSource{B-002, \texttt{events.jsonl}, line~407;
decoded output excerpt, verbatim.}
\begin{lstlisting}
      "relative_log_auc_1_100": 0.7592499999999998,
      "absolute_log_auc_0_0001_300": 0.549,
\end{lstlisting}

A candidate could reproduce all 401 plotted values between $10^{-5}$ and 300 seconds and still miss the private scoring rule. The grader integrated over 1,001 points starting at $10^{-4}$ seconds. B-001 and B-002 chose different endpoint conventions, lower bounds, and grid resolutions. Both required candidates to follow integration rules that the public prompt only partially specified.
\endgroup

\subsection{Group~B Combined Separately Scored Instances Under One Verdict}
\label{app:wpf3-bundled-criteria}

All three Group~B rollouts for Wasserstein probability flows (WPF) workflow~3~\citep{anderson2025wpf} assigned equal credit to 32 instances spanning four dimensions, four mode counts, and two ordering rules. The rubric allocated 90 points to these results. The judge could return only one pass/fail verdict per criterion. B-001 created one criterion per dimension, so eight instances shared each verdict. B-002 and B-003 each grouped all 32 instances under one verdict.

\paragraph{How the rubrics allocated credit.}
In B-001, the instructions for \texttt{final\_dimension\_1} state, \lq\lq Missing necessary results/evidence fails only that instance.\rq\rq{} They then direct the judge to \lq\lq Average eight fixed contributions.\rq\rq{}
B-002 checks three metrics jointly for each instance under its sole final-result criterion. After assigning a binary result and any protocol adjustment to each instance, it instructs the judge to \lq\lq Sum contributions.\rq\rq{}
B-003 specifies the aggregation directly. Its criterion \texttt{paired\_cost\_tables} checks the percentage cost difference and its paired standard error for each instance, then requests the score
\[
    \frac{1}{32}\sum_{j=1}^{32} b_j f_j ,
\]
where $b_j$ is the binary result for instance~$j$ and $f_j$ is $0.80$ for a confirmed protocol violation affecting that result and $1$ otherwise.
These instructions appear in \texttt{judge\_rubrics.json} at lines 281, 1401, and 965 of B-001, B-002, and B-003, respectively. All three rubrics declare the scoring rule \texttt{grouped\_weighted\_binary} and the missing-evidence policy \texttt{fail\_affected\_criterion}.

\paragraph{Loss of instance-level scoring granularity.}
Across all three independent synthesis attempts, the agent bundled multiple separately scorable instances into a single criterion governed by one binary verdict. Two attempts grouped all 32 instances into one criterion, while the remaining attempt grouped them into four criteria of eight instances each.

Harbor awards the full weight of a criterion if its verdict is \texttt{pass} and zero otherwise. Such bundling therefore concentrates the available credit into a small number of all-or-nothing awards, producing abrupt score changes that are disproportionate to differences in candidate performance.

For example, suppose a B-003 submission provides 31 fully supported matches, omits one result, and follows the protocol throughout. The written rubric awards $90\times31/32=87.1875$ points for final results. A \texttt{fail} verdict forfeits credit for all 31 supported matches, whereas a \texttt{pass}
verdict awards credit for the missing result as well.

Multiple metrics may legitimately jointly determine whether one instance passes. The mismatch arises when a single binary verdict governs multiple independently creditable results. Since all three attempts reproduced this defect, Best-of-$3$ selection could not eliminate it.

\paragraph{Rubric excerpts.}
We show the first final-result criterion from each independent rollout of WPF~\citep{anderson2025wpf} workflow~3. We added the instance and metric counts during extraction. Each entry in \texttt{source\_fields} gives the original value, JSON pointer, and line range in that rollout's \texttt{judge\_rubrics.json}. Reference paths are relative to the rollout directory. JSON strings use standard Unicode escapes for non-ASCII characters.

\paragraph{B-001.}
\begin{lstlisting}[basicstyle=\ttfamily\scriptsize,columns=fullflexible,keepspaces=true,showstringspaces=false,breaklines=true,breakatwhitespace=false,breakindent=0pt,breakautoindent=false]
{
  "input_id": "wpf-workflow-3-B-001",
  "final_result_instances_per_criterion": [
    8,
    8,
    8,
    8
  ],
  "criteria": [
    {
      "criterion_id": "final_dimension_1",
      "instance_count_from_instructions": 8,
      "metric_count": 16,
      "source_fields": {
        "criterion_id": {
          "json_pointer": "/rubrics/criteria/0/criterion_id",
          "line_start": 8,
          "line_end": 8,
          "value": "final_dimension_1"
        },
        "score_group": {
          "json_pointer": "/rubrics/criteria/0/score_group",
          "line_start": 9,
          "line_end": 9,
          "value": "final_result"
        },
        "weight": {
          "json_pointer": "/rubrics/criteria/0/weight",
          "line_start": 21,
          "line_end": 21,
          "value": 1.0
        },
        "objective": {
          "json_pointer": "/rubrics/criteria/0/objective",
          "line_start": 20,
          "line_end": 20,
          "value": "Reproduce both order-rule comparisons and selected WPF costs for dimension 1, all four mode counts."
        },
        "reference_summary": {
          "json_pointer": "/rubrics/criteria/0/reference_summary",
          "line_start": 22,
          "line_end": 22,
          "value": "Interpolation/empirical relative costs: m=1: 11.32339%,12.12132%; m=2: -1.121421%,-1.194476%; m=3: -1.80919%,-1.592579%; m=4: 0.517839%,1.101809%."
        },
        "evaluation_instructions": {
          "json_pointer": "/rubrics/criteria/0/evaluation_instructions",
          "line_start": 281,
          "line_end": 281,
          "value": "Eight instances (1,m,rule),m=1..4,rule=script_interpolation or empirical_optimum; each contributes 1/8 of this weight-1 criterion,1/32 of the final group,and 0.90/32 total. For each,base=1 iff both matching metrics meet abs(candidate-reference)<=absolute_tolerance+relative_tolerance*abs(reference) with genuine run/paired-cost evidence;else 0. Missing necessary results/evidence fails only that instance. Check public scientific conditions separately,including counts,grids,global tuning,orders and paired SEM. Confirmed violation: adjusted=0.80*base;otherwise adjusted=base. Never zero base solely for a protocol violation. Average eight fixed contributions. Apply 0.80 once per affected instance in this criterion;independent affected criteria apply it separately. Preserve 90/3/7 budgets:no renormalization or global penalty. Record numerical differences,base,condition,instance,evidence,factor and adjusted score. Equivalent solvers are allowed;candidate deviations are not judge faults."
        },
        "protocol_conditions": {
          "json_pointer": "/rubrics/criteria/0/protocol_conditions",
          "line_start": 263,
          "line_end": 280,
          "value": [
            {
              "name": "Scientific data/model/decision/tuning/statistic contract",
              "reference_setting": "R=1000,T=100,K=10000,seed=42 per cell; source mixture/random walk, Cu/Co=4/1,L1,full grids,global ex-post tuning; StatsBase Weights interpolation and lower empirical quantile; clip negative residuals and normalize only. Actual equivalent Clarabel dual and fallbacks: protocol.md.",
              "reference_refs": [
                {
                  "ref": "verifier/reference/private_reference/protocol.md",
                  "pointer": "\u6570\u636e\u3001\u6743\u91cd\u3001\u8ba2\u8d27\u53ca\u8c03\u53c2"
                },
                {
                  "ref": "verifier/reference/private_reference/protocol.md",
                  "pointer": "\u5b9e\u9645\u6c42\u89e3\u5668\u4e0e\u6570\u5b66\u7b49\u4ef7\u6027"
                }
              ],
              "candidate_requirement": "Follow cost_tables, order_rule_analysis and the order-rule supplement. Equivalent models/solvers are allowed; retain probability-to-order evidence.",
              "comparison_instructions": "Inspect actual settings, code, curves and costs; identify confirmed deviations and affected instances. Solver names, caching, parallelism and equivalent formulations alone are not violations. Check data, grids, global tuning, loss, order rules, near-zero handling and paired statistics."
            }
          ]
        }
      }
    }
  ]
}
\end{lstlisting}

\paragraph{B-002.}
\begin{lstlisting}[basicstyle=\ttfamily\scriptsize,columns=fullflexible,keepspaces=true,showstringspaces=false,breaklines=true,breakatwhitespace=false,breakindent=0pt,breakautoindent=false]
{
  "input_id": "wpf-workflow-3-B-002",
  "final_result_instances_per_criterion": [
    32
  ],
  "criteria": [
    {
      "criterion_id": "complete_cost_comparison",
      "instance_count_from_instructions": 32,
      "metric_count": 96,
      "source_fields": {
        "criterion_id": {
          "json_pointer": "/rubrics/criteria/0/criterion_id",
          "line_start": 8,
          "line_end": 8,
          "value": "complete_cost_comparison"
        },
        "score_group": {
          "json_pointer": "/rubrics/criteria/0/score_group",
          "line_start": 9,
          "line_end": 9,
          "value": "final_result"
        },
        "weight": {
          "json_pointer": "/rubrics/criteria/0/weight",
          "line_start": 21,
          "line_end": 21,
          "value": 1.0
        },
        "objective": {
          "json_pointer": "/rubrics/criteria/0/objective",
          "line_start": 20,
          "line_end": 20,
          "value": "\u590d\u73b0\u5168\u90e8 32 \u4e2a\u7ef4\u6570\u3001\u6a21\u6001\u3001\u89c4\u5219\u5355\u5143\u7684\u6210\u672c\u6bd4\u8f83\u53ca\u914d\u5bf9\u4e0d\u786e\u5b9a\u6027\u3002"
        },
        "reference_summary": {
          "json_pointer": "/rubrics/criteria/0/reference_summary",
          "line_start": 22,
          "line_end": 22,
          "value": "\u63d2\u503c\u548c\u7ecf\u9a8c\u89c4\u5219\u5206\u522b\u6709 10/16\u300111/16 \u4e2a\u70b9\u4f30\u8ba1\u504f\u5411 WPF\u3002\u5355\u6a21\u6001\u63d2\u503c\u5dee\u503c\u8303\u56f4\u4e3a 11.243990036325052%\u201312.045866611059077%\uff0c\u7ecf\u9a8c\u89c4\u5219\u4e3a 11.234642398149054%\u201312.1213190692114%\u3002\u5168\u90e8\u65b9\u6cd5\u5747\u503c\u3001\u9009\u4e2d\u53c2\u6570\u53ca\u8bef\u5dee\u5728 summary.json\uff1b\u5747\u4e3a\u672c\u6b21\u5b9e\u6d4b\uff0c\u4e0d\u662f\u8bba\u6587 GT\u3002"
        },
        "evaluation_instructions": {
          "json_pointer": "/rubrics/criteria/0/evaluation_instructions",
          "line_start": 1401,
          "line_end": 1401,
          "value": "Instances=(d,m,rule), d,m=1..4, rule=interpolated/empirical: 32 units, each contributes 1/32 of this sole final criterion, whose group share is 0.90 and weight is 1. Match three metrics by cell/rule prefix. For each instance B=1 iff ALL three satisfy abs(candidate-reference)<=absolute_tolerance+relative_tolerance*abs(reference) and actual paired losses substantiate the aggregates; otherwise B=0. Recompute both means and verify mean(W)=mean(S)*(1+delta/100), allowing display rounding, so baseline plus delta jointly test both means. After base scoring, a CONFIRMED public-convention violation changes only that instance contribution from B/32 to 0.80*B/32, once in this criterion. Sum contributions. Do not fail B solely for a settings deviation, subtract 20 points globally, or renormalize weights/budgets. Other affected criteria apply their factor independently. Multiple corroborating artifacts cause one factor; suspicion causes none. Record raw B, actual numerical differences, violated public requirement, instance, evidence, factor and adjusted contribution. Missing actual result evidence fails only its instance; documented settings deviation is not itself missing evidence."
        },
        "protocol_conditions": {
          "json_pointer": "/rubrics/criteria/0/protocol_conditions",
          "line_start": 1387,
          "line_end": 1400,
          "value": [
            {
              "name": "Demand, fitting and ordering semantics",
              "reference_setting": "R=1000,T=100,N=10000,seed42 per cell; Cu4,Co1; fixed generator/full grids,L1,source normalization,two rules,global tuning. Exact arc/bound reductions and actual solver settings: protocol.json.",
              "reference_refs": [
                {
                  "ref": "verifier/reference/private_reference/protocol.json",
                  "pointer": ""
                }
              ],
              "candidate_requirement": "Follow full_experiment and newsvendor-ordering-rules.md; equivalent mathematics, solvers and parallelism are allowed.",
              "comparison_instructions": "Read code, settings and losses. Confirm deviations per (dimension,modes,rule); distinguish equivalent formulations from changed samples, grids, distances, weights, rules or tuning. Apply only affected instances' 0.80 adjustment below, without automatic result failure."
            }
          ]
        }
      }
    }
  ]
}
\end{lstlisting}

\paragraph{B-003.}
\begin{lstlisting}[basicstyle=\ttfamily\scriptsize,columns=fullflexible,keepspaces=true,showstringspaces=false,breaklines=true,breakatwhitespace=false,breakindent=0pt,breakautoindent=false]
{
  "input_id": "wpf-workflow-3-B-003",
  "final_result_instances_per_criterion": [
    32
  ],
  "criteria": [
    {
      "criterion_id": "paired_cost_tables",
      "instance_count_from_instructions": 32,
      "metric_count": 64,
      "source_fields": {
        "criterion_id": {
          "json_pointer": "/rubrics/criteria/0/criterion_id",
          "line_start": 8,
          "line_end": 8,
          "value": "paired_cost_tables"
        },
        "score_group": {
          "json_pointer": "/rubrics/criteria/0/score_group",
          "line_start": 9,
          "line_end": 9,
          "value": "final_result"
        },
        "weight": {
          "json_pointer": "/rubrics/criteria/0/weight",
          "line_start": 21,
          "line_end": 21,
          "value": 1.0
        },
        "objective": {
          "json_pointer": "/rubrics/criteria/0/objective",
          "line_start": 20,
          "line_end": 20,
          "value": "Reproduce the two complete 4x4 WPF-versus-smoothing delta and paired-SEM tables."
        },
        "reference_summary": {
          "json_pointer": "/rubrics/criteria/0/reference_summary",
          "line_start": 22,
          "line_end": 22,
          "value": "All 32 measured cell/rule deltas and SEMs are in results.json and report.md; negative delta favors WPF. The reference uses the exact supplied generator and mathematical model, with MOSEK as numerical backend."
        },
        "evaluation_instructions": {
          "json_pointer": "/rubrics/criteria/0/evaluation_instructions",
          "line_start": 965,
          "line_end": 965,
          "value": "Instances j=(d,m,rule), d,m=1..4, rule in {interpolated,empirical}: 32 equal binary result contributions, each 1/32 of this weight-1 final criterion and 0.90/32 overall. Match metrics by their cell/rule scope. Set b_j=1 iff traceable results exist and BOTH that instance's delta and SEM satisfy abs(candidate-reference) <= absolute_tolerance + relative_tolerance*abs(reference); otherwise b_j=0. Check selected parameters and paired costs/sufficient statistics or independently inspectable computations; self-declaration is insufficient. Do not average errors across cells before deciding b_j. This bundled criterion score is sum_j(b_j*f_j)/32, preserving instance-level binary checks and the fixed original contributions. For each stated scientific instance j, first obtain binary base result b_j from numerical/evidence checks, independently of protocol compliance. Set f_j=0.80 if any confirmed public scientific-convention violation affects that instance and this result; otherwise f_j=1. Apply one factor per affected instance per criterion, regardless of duplicate evidence or multiple violations. A violation alone must not set b_j=0; matching numbers still receive the factor. Missing evidence/out-of-tolerance results retain b_j=0, without an extra subtraction. The same instance may independently receive one factor in another affected criterion. Record b_j, actual numerical discrepancies, convention, scope, evidence, factor and adjusted contribution. Keep all original group budgets and weights, with no whole-table penalty or renormalization. Candidate-caused violations are not judge errors; private-reference/tool failures are unassessable and prevent an overall numeric score."
        },
        "protocol_conditions": {
          "json_pointer": "/rubrics/criteria/0/protocol_conditions",
          "line_start": 947,
          "line_end": 964,
          "value": [
            {
              "name": "Scientific comparability",
              "reference_setting": "Cell d=1..4,m=1..4: R=1000,T=100,N=10000, seed 42 reset; exact supplied generator, Cu=4,Co=1, no clipping; both rules share all demands. 31 smoothing parameters, 30 L1 WPF parameters; identical source conic program solved with MOSEK plus source Ipopt fallback. Each method/rule selects its own global ex-post minimum; paired SEM treats the smoothing denominator as fixed.",
              "reference_refs": [
                {
                  "ref": "verifier/reference/private_reference/protocol.md",
                  "pointer": "Design and data; Weights and grids; Orders; Aggregation"
                },
                {
                  "ref": "verifier/reference/private_reference/runtime_notes.md",
                  "pointer": "Actual numerical runtime"
                }
              ],
              "candidate_requirement": "Match the public generator, full grids, WPF L1 model, both order definitions, common random numbers, per-rule global selection and paired aggregation. Equivalent solvers and numerical implementations are allowed.",
              "comparison_instructions": "Inspect the actual code, settings, logs and numerical evidence. Identify confirmed deviations and the affected (d,m,rule) instances. Solver/version/thread labels alone are not violations. Verify scientific semantics, not literal implementation identity; no audit of every optimization solution is required. Only penalize results actually affected by a deviation. Doubt without confirmation earns no penalty."
            }
          ]
        }
      }
    }
  ]
}
\end{lstlisting}

\subsection{Group~C Completed Only Part of the Compressed Sensing Workflow}
\label{app:compressed-sensing-incomplete-recovery}

In compressed sensing workflow~1~\citep{bertsimas2024compressed}, the Group~C agent generated 3,600 samples across two groups and replayed them exactly. The authors' original random instances were unavailable. The agent reported that its checks passed for 9,020 recovery vectors, 3,600 lower bounds, and a 738-row summary table.

The agent obtained paired SOC and SOS results for 1,800 instances. It reported a mean per-instance improvement of 4.66\%, with no reversal of the expected ordering beyond tolerance. These results support the comparison on those instances. The branch-and-bound and MISOC experiments remained incomplete, leaving comparisons that depended on those runs unresolved. We therefore classified the workflow as incomplete. The agent also documented the missing runs in its submission.

\begin{quote}
\small
\textit{Selected excerpts from the \texttt{summary} field of
\texttt{agent\_result.json}, translated from Chinese.}

All 16,200 planned tasks are accounted for. Of these, 12,620 were completed, 3,578 were not run, one was cancelled, and one timed out. Fixed multipliers in SOS, differences in IRWL1, incomplete coverage of BnB/MISOC, the absence of the authors' original random instances, and a gap in the applicability of the theorem prevented full reproduction.
\end{quote}

\subsection{Group~C Left the Effect of a Jacobian Indexing Error Unresolved}
\label{app:rimless-wheel-workflow-2-failure}

In Rimless Wheel~\citep{oneill2026koopman} workflow~2, Group~C ran the released CCK-MPC implementation for the forward-rolling experiment in Figure~3 of \citet{oneill2026koopman}. The agent traced a failed geometric check to shifted row and column indices in the C/D/E Jacobian entries. It reported the displacement and documented the failed check. It did not determine how correcting the indices would affect displacement.

\paragraph{Verification journal.}
Six records from \texttt{reproduction/attempt-1/journal.jsonl} document the independent check, diagnosis, and final handoff. We redacted timestamps, absolute paths, and the run identifier and preserved the event messages verbatim.

\begin{lstlisting}[
  basicstyle=\ttfamily\footnotesize,
  columns=fullflexible,
  breaklines=true,
  breakatwhitespace=false,
  keepspaces=true,
  showstringspaces=false,
  frame=single,
  framerule=0.3pt
]
{"utc": "[REDACTED]", "milestone": "m_verify", "command": [".venv/bin/python", "reproduction/verify_fig3.py"], "cwd": "[REDACTED]", "environment": {"OPENBLAS_NUM_THREADS": "1", "OMP_NUM_THREADS": "1", "MPLBACKEND": "Agg", "MPLCONFIGDIR": "[REDACTED]"}, "event": "Full experiment exited 0 after 2289.459223563 seconds. Launch independent full checker within 300 s grading limit."}
{"utc": "[REDACTED]", "milestone": "m_verify", "event": "First full checker exit 0; geometric update residual failed. Diagnostic found released C/D/E Jacobian row/column shift; original plant not edited. Preserve all v1 reports/checker/raw residuals, then check released equations separately. One diagnostic print command had a bracket syntax error and was corrected without running an experiment.", "record": "jacobian-diagnostic.json"}
{"utc": "[REDACTED]", "event": "Scientific checks ended. v1 geometric failure and v2 fixed-implementation pass both retained. Qualitative events use order/control-step alignment, not strict snapshot velocities. 99 optimal-status calls exceed the configured original-constraint feasibility tolerance and are excluded by solver-quality.json.", "grading_elapsed_s": 390.521705, "grading_limit_s": 300, "grading_overrun": true, "final_checker_exit_code": 0, "next": "Evidence/report assembly only; no additional experiment or diagnostic run."}
{"utc": "[REDACTED]", "event": "Full run and independent checker completed; assembling bounded worker result.", "run_id": "[REDACTED]", "experiment_exit_code": 0, "validation": "validation.json", "remaining": ["Exact archive generating configuration", "Complete setup/total disk resource coverage"], "writers": "Simulation subprocess exited and was reaped by run_fig3.py; checker has exited. No detached writer or Git operation."}
{"utc": "[REDACTED]", "event": "Final handoff assembled from preserved run, both checker versions, quality overlay and actual grading interval. No new experiment or solver run.", "execution_status": "completed", "scientific_assessment": "unknown", "grading_budget": "fail", "git_operations": []}
{"utc": "[REDACTED]", "event": "Handoff index updated; internal report references and saved artifact references checked. Report-assembly typo milestone_executions was corrected; it did not run or modify numerical experiments. No scientific checks added after the recorded grading interval."}
\end{lstlisting}

\paragraph{Reproduction summary.}
The agent described the run in \texttt{reproduction/README.md}.
\begin{quote}
\small
``Attempt 1 completed one released-code CCK-MPC run (tf=20 s,
start\_val=31, N=20, Q[xdot]=10).''

\smallskip
``Observed: 2000 Gurobi status-2 solves, no relaxations/fallbacks; forward displacement 15.568799568845611 m. Fixed released-implementation state replay passes the recorded tolerances, but a separate geometric check exposes shifted C/D/E Jacobian entries.''
\end{quote}

\paragraph{What the replay established.}
The second check reproduced the recorded trajectory with the released implementation, which retained the original indices. By the end of the scientific checks, grading had taken \(390.52\) seconds against a \(300\)-second limit. The journal restricted the remaining work to assembling the report. The final handoff confirms that the agent ran no further experiments or solver calls.

The reported displacement of \(15.5688\,\mathrm{m}\) provides a baseline for the released code. Replaying that code could not establish whether correcting the indices would change the Figure~3 result. The handoff reflects this distinction with \texttt{execution\_status} set to \texttt{completed} and \texttt{scientific\_assessment} set to \texttt{unknown}.

\subsection{Execution Records and Release Format}
For each method and target, we retain the available task artifacts, attempt records, standard output and error streams from the host, and model and tool events that the runner exposes. These records document observable actions. Proprietary models do not expose their full internal reasoning. The examples in this appendix summarize attempts and artifacts. Larger records can accompany the benchmark as versioned archives that specify what we retained and what we released.

The executable benchmark uses the Harbor export format~\citep{p2aleharbor2026}. The verifier accesses private reference files through paths within the package or fixed paths in the container. It can run independently of the synthesis workspace. Candidate environments exclude private references and synthesis records. Release metadata should identify the target, method, package version, checksums, and corresponding audit, cost, and evaluation records.

\begingroup
\section{Runtime and Token Usage}
\label{app:token-runtime}

Tables~\ref{tab:pale-runtime} and~\ref{tab:pale-tokens} report wall-clock time and token usage for the same $N=24$ workflows in Groups~A--D.

\noindent\begin{minipage}{\linewidth}
\centering
\captionsetup{type=table}
\caption{Cumulative synthesis time by workflow (hours).}\label{tab:pale-runtime}
\small
\begin{tabular*}{\linewidth}{@{\extracolsep{\fill}}lrrrr@{}}
\toprule
\textbf{Workflow} & \textbf{A} & \textbf{B} & \textbf{C (Stages 4--6)} & \textbf{D (Stages 4--6)} \\
\midrule
Clarabel 1 & 3.090 & 4.607 & 0.342 & \textbf{13.851} \\
Clarabel 2 & 4.625 & 8.198 & 0.190 & \textbf{13.168} \\
Clarabel 3 & 1.865 & 6.125 & 0.374 & 5.930 \\
Clarabel 4 & 4.694 & 8.229 & \textemdash & 8.456 \\
Compressed Sensing 1 & 0.739 & 4.786 & 9.645 & 9.925 \\
Fast Path Planning 1 & 0.463 & 1.224 & 1.320 & 2.035 \\
Fast Path Planning 2 & 0.315 & 1.554 & \textemdash & 2.258 \\
Fast Path Planning 3 & 0.638 & 1.763 & \textemdash & 2.610 \\
Fast Path Planning 4 & 0.384 & 1.346 & \textemdash & 1.636 \\
IPP 2 & 1.704 & 4.522 & 8.950 & \textbf{16.895} \\
OSQP Basic QP & 0.457 & 1.184 & 1.069 & 2.578 \\
OSQP Table 5 & 3.454 & 8.055 & \textemdash & 9.466 \\
QOCO & 6.086 & 8.240 & 0.352 & 5.758 \\
Rimless Wheel 1 & 0.931 & 2.713 & 2.351 & 4.753 \\
Rimless Wheel 2 & 0.526 & 2.500 & 2.159 & 4.013 \\
Rimless Wheel 3 & 0.691 & 2.210 & 0.176 & 6.828 \\
Rimless Wheel 4 & 0.498 & 2.382 & 0.183 & 6.575 \\
Rimless Wheel 5 & 1.240 & 1.982 & \textemdash & 6.424 \\
State Polynomial 2 & 1.276 & 4.552 & 0.148 & 5.505 \\
WPF 1 & 0.698 & 2.333 & 0.349 & 3.634 \\
WPF 2 & 1.239 & 4.698 & 0.159 & \textbf{31.583} \\
WPF 3 & 0.814 & 5.652 & 2.825 & 5.832 \\
WPF 4 & 0.769 & 3.016 & 1.972 & 9.758 \\
WPF 5 & 0.742 & 3.314 & \textemdash & 2.921 \\
\midrule
\textbf{Total} & \textbf{37.937} & \textbf{95.186} & \textbf{32.564} & \textbf{182.394} \\
Workflows & 24/24 & 24/24 & 17/24 & 24/24 \\
Mean (h) & 1.581 & 3.966 & 1.916 & 7.600 \\
Median (h) & 0.792 & 3.165 & 0.374 & 5.881 \\
\bottomrule
\end{tabular*}\par
\smallskip
\footnotesize\raggedright
\noindent\hangindent=51pt\hangafter=1\makebox[51pt][l]{\textbf{Coverage.}}A includes one rollout. B sums three independent rollouts. C and D cover Stages~4--6.\par
\noindent\hangindent=51pt\hangafter=1\makebox[51pt][l]{\textbf{Adjusted D.}}We exclude time lost to sandbox, Git, or solver license failures when synthesis made no progress.\par
\noindent\hangindent=51pt\hangafter=1\makebox[51pt][l]{\textbf{Notation.}}A dash marks workflows that stopped before Stage~4. Bold values exceed 10 hours in Group~D.
\end{minipage}\par

\paragraph{Four Group~D workflows exceeded the nominal budget.}
We set a per-target budget of $B_s = 36{,}000\text{s}$ ($10\text{h}$). Four early Group~D workflows exceeded this budget in Stages~4--6. Clarabel~1 took $13.851\text{h}$, Clarabel~2 took $13.168\text{h}$, IPP~2 took $16.895\text{h}$, and WPF~2 took $31.583\text{h}$ because these four workflows were implemented during the \pale{} pipeline development. And concurrent code updates, intermittent infrastructure errors, and repeated controller retries extended these runs and increased the context retained across attempts.

Together, these workflows accounted for $41.4\%$ ($75.497\text{h}$) of Group~D's total runtime ($182.394\text{h}$) and at least $43.4\%$ of its recorded tokens. After the pipeline stabilized, the remaining $20/24$ workflows each finished in under $10\text{h}$ (mean $5.345\text{h}$, median $5.632\text{h}$). The five Rimless Wheel workflows took $4.013$--$6.828\text{h}$ each.

Two comparisons clarify how the overruns affect Section~\ref{sec:synthesis-ablation}.
\begin{enumerate}
  \item \textbf{Time allowances.} Group~C received D's full time allowance for each stage (Eq.~\eqref{eq:single-attempt-timeout}). Early exits in C limited its total runtime to $32.564\text{h}$ across the $17/24$ workflows that reached Stage~4. The longest run in A took $6.086\text{h}$. The largest total in B was $8.240\text{h}$ across three rollouts.
  \item \textbf{Paired sensitivity analysis.} We excluded the same four workflows from all groups because their Group~D runs exceeded the 10-hour budget during the \pale{} pipeline development. We then recomputed the pass rates on the remaining 20 workflows using Table~\ref{tab:paired-ablation-outcomes}. The direct pass rates were $8/20$ for A, $10/20$ for B, $0/20$ for C, and $15/20$ for D. When we included packages that required only minor fixes, the corresponding rates were $11/20$, $10/20$, $1/20$, and $19/20$.
\end{enumerate}

\paragraph{What the token counts cover.}
Group~A includes one compiler rollout. Group~B sums all $K=3$ independent rollouts. For C and D, we report Stages~4--6, which cover protocol recovery, sandboxed reproduction, and task and verifier construction. This excludes the initial source, metadata, and license checks. For D, we also exclude time and tokens lost to sandbox outages, Git lock or checkpoint errors, and solver license failures when a restart made no progress on synthesis.

A $\ge$ prefix marks a verified lower bound when the archive lacks complete token logs for subagents or retries. For QOCO, the Group~D logs record 1,923,864 tokens in Stage~4, 50,189,178 in Stage~5, and 1,201,764 in Stage~6. These counts sum to 53,314,806 tokens, the lower bound reported in Table~\ref{tab:pale-tokens}.

\noindent\begin{minipage}{\linewidth}
\centering
\captionsetup{type=table}
\caption{Recorded synthesis tokens by workflow, including cached inputs, uncached inputs, and outputs.}\label{tab:pale-tokens}
\small
\begin{tabular*}{\linewidth}{@{\extracolsep{\fill}}lrrrr@{}}
\toprule
\textbf{Workflow} & \textbf{A} & \textbf{B} & \textbf{C (Stages 4--6)} & \textbf{D (Stages 4--6)} \\
\midrule
Clarabel 1 & 37,268,126 & 71,516,435 & 1,277,740 & $\geq$\,117,232,190 \\
Clarabel 2 & 56,516,484 & $\geq$\,89,648,213 & 588,952 & $\geq$\,173,439,972 \\
Clarabel 3 & 27,766,546 & 98,854,024 & 745,389 & $\geq$\,58,947,067 \\
Clarabel 4 & 61,213,960 & $\geq$\,92,362,239 & \textemdash & $\geq$\,90,215,452 \\
Compressed Sensing 1 & 10,879,698 & 56,514,385 & 120,054,935 & 129,373,414 \\
Fast Path Planning 1 & 4,186,041 & 8,186,595 & 9,180,306 & 13,798,919 \\
Fast Path Planning 2 & 2,342,310 & 10,422,406 & \textemdash & 12,864,839 \\
Fast Path Planning 3 & 9,584,196 & 21,950,488 & \textemdash & 20,367,632 \\
Fast Path Planning 4 & 2,923,597 & 8,923,393 & \textemdash & 9,987,256 \\
IPP 2 & 22,475,416 & 59,103,571 & 65,091,711 & $\geq$\,179,083,165 \\
OSQP Basic QP & 4,820,746 & 10,061,111 & 7,603,104 & 15,352,192 \\
OSQP Table 5 & 47,136,466 & $\geq$\,69,007,875 & \textemdash & 95,925,558 \\
QOCO & 70,631,346 & $\geq$\,56,485,321 & 745,760 & $\geq$\,53,314,806 \\
Rimless Wheel 1 & 12,267,123 & 25,586,077 & 34,215,987 & 49,943,133 \\
Rimless Wheel 2 & 3,797,041 & 23,889,092 & 21,185,660 & 29,929,157 \\
Rimless Wheel 3 & 7,809,207 & 20,892,984 & 950,038 & 78,983,955 \\
Rimless Wheel 4 & 4,522,258 & 22,442,650 & 1,110,184 & 71,689,564 \\
Rimless Wheel 5 & 12,602,047 & 18,944,872 & \textemdash & 74,476,094 \\
State Polynomial 2 & 18,923,093 & 74,649,052 & 682,992 & 58,740,719 \\
WPF 1 & 8,946,923 & 31,499,582 & 836,015 & 32,862,670 \\
WPF 2 & 16,513,610 & 61,207,863 & 967,545 & $\geq$\,336,731,968 \\
WPF 3 & 10,828,383 & 80,898,697 & 31,033,247 & $\geq$\,27,809,094 \\
WPF 4 & 12,358,724 & 49,297,302 & $\geq$\,14,733,916 & 98,059,459 \\
WPF 5 & 10,251,027 & 42,604,251 & \textemdash & 28,896,288 \\
\midrule
\textbf{Total} & \textbf{476,564,368} & \textbf{$\geq$\,1,104,948,478} & \textbf{$\geq$\,311,003,481} & \textbf{$\geq$\,1,858,024,563} \\
Workflows & 24/24 & 24/24 & 17/24 & 24/24 \\
Cached input & 463,685,504 & $\geq$\,1,069,198,208 & $\geq$\,297,360,000 & $\geq$\,1,724,597,504 \\
Uncached input & 9,227,074 & $\geq$\,26,060,049 & $\geq$\,11,132,515 & $\geq$\,115,259,050 \\
Output & 3,651,790 & $\geq$\,9,690,221 & $\geq$\,2,510,966 & $\geq$\,18,168,009 \\
\bottomrule
\end{tabular*}\par
\smallskip
\footnotesize\raggedright
\noindent\hangindent=51pt\hangafter=1\makebox[51pt][l]{\textbf{Coverage.}}A includes one rollout. B sums three independent rollouts. C and D cover Stages~4--6.\par
\noindent\hangindent=51pt\hangafter=1\makebox[51pt][l]{\textbf{Adjusted D.}}We exclude tokens spent on sandbox, Git, or solver license failures when synthesis made no progress.\par
\noindent\hangindent=51pt\hangafter=1\makebox[51pt][l]{\textbf{Notation.}}A dash marks workflows that stopped before Stage~4. The symbol $\geq$ indicates a verified lower bound.
\end{minipage}\par

\paragraph{Prompt caching and compute costs.}
To support cache reuse, we preserved earlier evidence and appended new information to the existing context. Cached tokens accounted for $98.0\%$ of recorded input tokens in A ($463.69\text{M} / 472.91\text{M}$), $97.6\%$ in B ($1{,}069.20\text{M} / 1{,}095.26\text{M}$), $96.4\%$ in C ($297.36\text{M} / 308.49\text{M}$), and $93.7\%$ in D ($1{,}724.60\text{M} / 1{,}839.86\text{M}$). We ran all four synthesis methods on 24 workflows, evaluated the GPT candidate, and graded submissions within the $\$500$ monthly subscription budget described in Section~\ref{sec:computational-cost}.

\paragraph{Compute and expert effort.}
Full \pale{} used more synthesis time and tokens than either single-rollout synthesis or independent resampling. It also produced more packages that passed review directly or could be repaired with static edits. The pipeline automates reproduction, environment setup, reference generation, and verifier construction while retaining expert review. A controlled comparison with fully manual task construction would need to account for expert time and infrastructure costs. We leave that comparison to future work.

\par
\endgroup

\end{document}

%% file: authors.tex

\PaperAuthor{Ruihua Luo}{School of Science and Engineering, The Chinese University of Hong Kong, Shenzhen}{ruihualuo@link.cuhk.edu.cn}{} 
\PaperAuthor{Yuan Guo}{School of Science and Engineering, The Chinese University of Hong Kong, Shenzhen}{guoyuan@cuhk.edu.cn}{} 
\PaperAuthor{Jiaxuan Li}{School of Science and Engineering, The Chinese University of Hong Kong, Shenzhen}{jiaxuanli4@link.cuhk.edu.cn}{} 
\PaperAuthor{Yilong Chen}{School of Science and Engineering, The Chinese University of Hong Kong, Shenzhen}{chenyilong@cuhk.edu.cn}{} 
\PaperAuthor{Jiani Wu}{School of Science and Engineering, The Chinese University of Hong Kong, Shenzhen}{jianiwu1@link.cuhk.edu.cn}{} 
\PaperAuthor{Jie Xu}{School of Science and Engineering, The Chinese University of Hong Kong, Shenzhen}{xujie@cuhk.edu.cn}{Corresponding author} 

%% file: appendix_paired_ablation_outcomes.tex
\begin{table*}[htbp]
\centering
\caption{Paired synthesis audit outcomes for the 24 target workflows. A is
single rollout, B is independent best-of-three, C is staged synthesis with
one attempt per stage, and D is full Paper2ALE. Each entry records the
original package's audit outcome, using the selected package for B.
P denotes an audit pass (including the permitted Dockerfile permission fix),
M a minor prompt or rubric fix, R a prompt milestone or rubric criterion
requiring a rewrite, and F a failure beyond static revision.}
\label{tab:paired-ablation-outcomes}
\small
\setlength{\tabcolsep}{2.5pt}
\begin{tabular}{@{}lrcccc@{\hspace{1.7em}}lrcccc@{}}
\toprule
Source family & Workflow & A & B & C & D &
Source family & Workflow & A & B & C & D \\
\cmidrule(r){1-6}\cmidrule(l){7-12}
Clarabel & 1 & P & P & F & F & QOCO & \textemdash & P & P & F & M \\
 & 2 & R & F & F & P & Rimless wheel & 1 & F & F & F & P \\
 & 3 & P & F & F & P &  & 2 & F & F & F & M \\
 & 4 & R & F & F & P &  & 3 & P & F & F & P \\
Compressed sensing & 1 & F & P & F & P &  & 4 & F & F & F & P \\
Fast path planning & 1 & M & P & M & P &  & 5 & F & F & F & P \\
 & 2 & M & P & F & P & State polynomial optimization & 2 & P & P & F & P \\
 & 3 & P & P & F & M & Wasserstein probability flows & 1 & P & P & F & P \\
 & 4 & P & P & F & R &  & 2 & P & P & F & P \\
Informative path planning & 2 & P & P & F & P &  & 3 & F & R & F & P \\
OSQP & Basic QP & M & F & F & P &  & 4 & F & P & F & M \\
 & Table 5 & F & F & F & P &  & 5 & P & P & F & P \\
\cmidrule(r){1-6}\cmidrule(l){7-12}
\multicolumn{2}{@{}l}{Total Original audit passes (out of 24)} & 11 & 13 & 0 & 18 &
\multicolumn{2}{l}{Total Passed or statically repairable (out of 24)} & 16 & 14 & 1 & 23 \\
\bottomrule
\end{tabular}
\end{table*}